\documentclass[journal]{IEEEtran}

\newif\ifblind
\blindfalse

\usepackage{bm}

\title{Symmetry Need Not Be Broken: Cyclic Precedence in Decentralized Multi-Agent Planning}

\ifblind
\author{}
\else
\author{Zhihao Lin, Anh-Tu~Nguyen,~\IEEEmembership{Senior Member,~IEEE,} Hui Zhang,~\IEEEmembership{Fellow,~IEEE,} and Yoshinobu Kawahara%
\thanks{This work was supported in part by the Japan Society for the Promotion of Science (JSPS)
through the JSPS Postdoctoral Fellowship for Research in Japan (Fellow ID P26385), in part by
JSPS KAKENHI Grant Number JP26H02498, and in part by the Japan Science and Technology Agency (JST)
Moonshot R\&D Program under Grant No. JPMJMS263K.
(Corresponding author: Yoshinobu Kawahara.)}
\thanks{Zhihao Lin is with the Graduate School of Information Science and Technology, The University of Osaka,
Suita, Osaka 565-0871, Japan (e-mail: zhihao.lin@ist.osaka-u.ac.jp).}%
\thanks{Hui Zhang is with the School of Transportation Science and Engineering, Beihang University, Beijing 100191, China (e-mail: huizhang285@buaa.edu.cn).}
\thanks{Anh-Tu Nguyen is with the LAMIH UMR CNRS 8201 Laboratory, Universit\'e Polytechnique Hauts-de-France, and INSA Hauts-de-France, Valenciennes 59313, France (e-mail: tnguyen@uphf.fr).}%
\thanks{Yoshinobu Kawahara is with the Graduate School of Information Science and Technology, The University of Osaka, Suita, Osaka 565-0871, Japan, and also with the RIKEN Center for Advanced Intelligence Project, Tokyo 103-0027,
Japan (e-mail: kawahara@ist.osaka-u.ac.jp).}
}
\fi

\usepackage{booktabs}
\usepackage{colortbl}
\usepackage{xcolor}
\definecolor{hlAMSTD3}{RGB}{249, 225, 220}
\definecolor{clrAMSTD3}{RGB}{199, 62, 29}
\definecolor{lightcyan}{RGB}{216,241,227}

\usepackage{tikz}
\usepackage{pgfplots}
\pgfplotsset{compat=1.17}
\definecolor{vehSN}{RGB}{75,166,151}
\definecolor{vehEW}{RGB}{212,65,58}
\definecolor{orderpurple}{RGB}{126,106,158}
\definecolor{oursgreen}{RGB}{225,245,234}
\definecolor{researchgreen}{RGB}{90,150,120}
\definecolor{pink}{RGB}{248,182,182}
\usepackage{array}
\usepackage{makecell}
\usepackage{algorithm}
\usepackage{algpseudocode}
\usepackage{multirow}

\usepackage{amsmath, amssymb}

\newtheorem{theorem}{Theorem}
\newtheorem{lemma}{Lemma}
\newtheorem{proposition}{Proposition}
\newtheorem{corollary}{Corollary}
\newtheorem{definition}{Definition}
\newtheorem{assumption}{Assumption}

\usepackage{amsfonts}
\DeclareMathOperator*{\argmin}{arg\,min}
\newenvironment{threeparttable}{}{}
\newenvironment{tablenotes}{\par\vspace{2pt}\footnotesize\raggedright\def\item{}\noindent\ignorespaces}{\par}
\usepackage{graphicx}
\usepackage{tabularx}
\usepackage{cite}
\usepackage[strings]{underscore}
\usepackage{hyperref}

\newcommand{\Inv}{\mathcal{O}^{\Gamma}}
\newcommand{\Feas}{\mathcal{O}_{\mathrm{feas}}}
\newcommand{\Js}{J_{\Sigma}}
\newcommand{\Psym}{\Pi_{\mathrm{sym}}}

\begin{document}

\maketitle

\begin{abstract}
Symmetric conflicts at unsignalized intersections are usually resolved by breaking the symmetry, through priorities, queues or reasoning depths. We show that this need comes from representing coordination as an order of the agents. No order of the agents can be symmetric, but a precedence deciding who passes first at each conflict point can: when agents of one symmetry orbit conflict, every symmetric precedence is cyclic, like a roundabout without an island. The per-point first-come-first-served precedence is such a cycle, stays the same near symmetry, and is delay-optimal in the precedence model of the standard two-lane intersection. A decentralized level-$k$ planner with one level for all vehicles keeps the symmetry, and its safety-anchored level-0 predicts this cycle. Eight vehicles from an exactly symmetric start cross without collision, communication or tie-breaking, and thirty-two, all in the intersection at once, keep the symmetry. Imposing an order costs 45--91\% more delay. In continuous traffic through seven real junctions and in closed loop with CARLA, with each vehicle playing only its nearest neighbors, the planner runs in real time at a cost independent of the traffic, completes every run without collision or lock, and clears more vehicles than SUMO's junction rules.
\end{abstract}

\begin{IEEEkeywords}
Multi-agent coordination, symmetry, level-$k$ reasoning, optimal control, unsignalized intersections.
\end{IEEEkeywords}

\section{Introduction}
\label{sec:intro}

\IEEEPARstart{D}{ecentralized} coordination is hardest when the conflict is symmetric. Vehicles that reach an unsignalized intersection at the same time from symmetric positions have no inherent priority, and the prevailing view is that coordination requires breaking this symmetry~\cite{yan2013survey}. Reservation-based intersection managers serve vehicles in a queue~\cite{dresner2008multiagent}, and optimization-based and sequencing formulations fix a crossing order~\cite{malikopoulos2018decentralized,ahn2018safety}. Game-theoretic and level-$k$ planners rely on leader--follower roles or heterogeneous reasoning depths~\cite{9781400,hang2020human,li2018game,10094029}. In multi-robot navigation, symmetric configurations trap safety-filtered controllers in deadlock, which is resolved by perturbation~\cite{grover2020symmetry,grover2023before} or by opinion dynamics that commit the agents to a side~\cite{martinez2025avocado}.

Yet symmetry need not be broken. Take the fully symmetric case. Eight vehicles approach a four-arm intersection at exactly the same distance and speed, so that nothing distinguishes them. Each runs the same decentralized level-$k$ planner, at the same level and with the same optimal control problem. They exchange no messages and cross without collision or deadlock, and no vehicle slows below its initial speed. The four left-turners pass the center together, like vehicles in a roundabout (Section~\ref{subsec:main}).

\begin{figure}[t]\centering
\begin{tikzpicture}[x=0.95cm,y=0.95cm,>=stealth,
  veh/.style={circle,draw,inner sep=0.6pt,minimum size=15pt,font=\footnotesize\bfseries,text=white},
  sn/.style={veh,fill=vehSN}, ew/.style={veh,fill=vehEW},
  pr/.style={->,thick,shorten <=1.5pt,shorten >=1.5pt},
  num/.style={font=\scriptsize,inner sep=1.2pt},
  lbl/.style={font=\footnotesize},
  ]
 \foreach \dx/\cap in {0/{(a) an order $1<2<3<4$}, 3.6/{(b) the precedence $F$}} {
  \begin{scope}[shift={(\dx,0)}]
   \node[lbl] at (0,-1.62) {\cap};
  \end{scope}}
 \begin{scope}[shift={(0,0)}]
  \node[sn] (a1) at (0,-1) {1}; \node[ew] (a2) at (1,0) {2};
  \node[sn] (a3) at (0,1) {3};  \node[ew] (a4) at (-1,0) {4};
  \draw[pr] (a1) -- node[num,pos=0.2,auto,swap]{1} node[num,pos=0.8,auto,swap]{2} (a2);
  \draw[pr] (a2) -- node[num,pos=0.2,auto,swap]{1} node[num,pos=0.8,auto,swap]{2} (a3);
  \draw[pr] (a3) -- node[num,pos=0.2,auto,swap]{1} node[num,pos=0.8,auto,swap]{2} (a4);
  \draw[pr,dashed] (a1) -- node[num,pos=0.2,auto]{2} node[num,pos=0.8,auto]{1} (a4);
 \end{scope}
 \begin{scope}[shift={(3.6,0)}]
  \node[sn] (b1) at (0,-1) {1}; \node[ew] (b2) at (1,0) {2};
  \node[sn] (b3) at (0,1) {3};  \node[ew] (b4) at (-1,0) {4};
  \draw[pr] (b1) -- node[num,pos=0.2,auto,swap]{1} node[num,pos=0.8,auto,swap]{2} (b2);
  \draw[pr] (b2) -- node[num,pos=0.2,auto,swap]{1} node[num,pos=0.8,auto,swap]{2} (b3);
  \draw[pr] (b3) -- node[num,pos=0.2,auto,swap]{1} node[num,pos=0.8,auto,swap]{2} (b4);
  \draw[pr] (b4) -- node[num,pos=0.2,auto,swap]{1} node[num,pos=0.8,auto,swap]{2} (b1);
  \draw[->,black!45] (0.32,0) arc[start angle=0,end angle=280,radius=0.32];
 \end{scope}
\end{tikzpicture}
\vspace{-1mm}
\caption{Four left-turners; arrows point from the vehicle that passes first to the one that passes second, and the numbers give the position of the point on each path. (a)~An order: vehicle~1 passes first at both of its points and vehicle~4 second at both; a $90^\circ$ rotation changes it. (b)~The precedence $F$: every vehicle passes first at its first point and second at its second. It is a directed cycle and invariant under the rotation (Theorem~\ref{thm:cycle}).}
\label{fig:concept}
\end{figure}
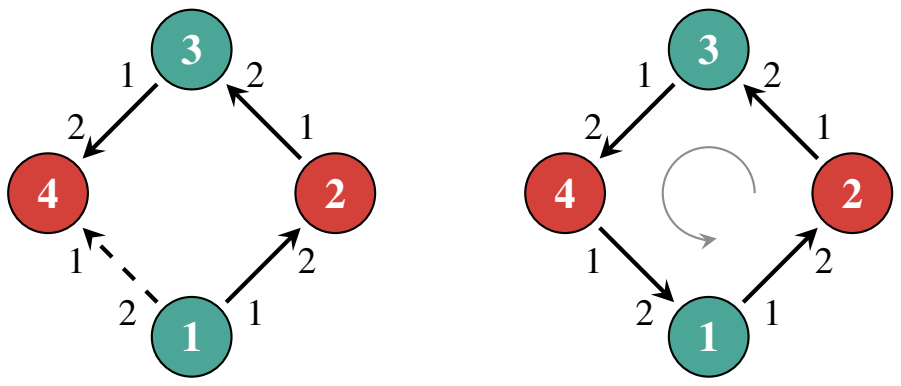

The explanation lies in the decision variable. A priority list, a reservation queue or a crossing sequence is an order of the agents, and no order of the agents in a symmetric conflict can be symmetric: some agent is first, and rotating the scene makes another agent first (Fig.~\ref{fig:concept}(a)). Coordination, however, only needs to decide who passes first at each conflict point. Such a conflict-point precedence can be symmetric, and a symmetric one is necessarily cyclic (Theorem~\ref{thm:cycle}): in Fig.~\ref{fig:concept}(b) each left-turner gives way to one neighbor and is given way by the other. A cycle among the agents is not a cycle in time. In Fig.~\ref{fig:concept}(b), each vehicle passes first at its earlier conflict point and second at its later one, so the cycle is driven through like a roundabout without an island, not waited on like a deadlock.

The precedence is also the better variable to optimize. A feasible symmetric precedence exists unless a symmetry exchanges the two agents of a conflict point, as for the opposite left-turners of Fig.~\ref{fig:graph}(b). In the standard two-lane intersection the symmetric precedence is the per-point first-come-first-served precedence, which is delay-optimal in the precedence model, so symmetry breaking is not needed there and an order-based coordinator pays for imposing one. Every order induces a conflict-point precedence, so this representation loses nothing away from symmetry, and near symmetry the first-come-first-served precedence stays constant while every equivariant order rule switches (Theorem~\ref{thm:near}, Fig.~\ref{fig:near}). The structural results use only the symmetry group and identity-free policies, so they extend to multi-robot coordination.

We define a price of symmetry, the gap between the best symmetric and the best overall precedence. It vanishes for the two-lane intersection and is positive, at larger clearances, for a compact intersection with double left-turn lanes, where every optimal precedence of the model is asymmetric and unfair. In closed loop the uniform planner is faster there than the best symmetry-breaking assignment: a positive price marks where breaking can pay, not where it does.

With identical problems and a solver that returns corresponding solutions for rotated problems (Assumption~\ref{ass:inv}), the closed loop of our decentralized level-$k$ planner is equivariant under the symmetries that preserve the level assignment (Proposition~\ref{prop:eq}), so uniform levels keep the full rotation group and an axis-alternating assignment at least the $180^\circ$ rotations. Equivariance alone does not select a good precedence. A safety-anchored level-0, a plan that every agent computes identically from the same observation, acts as a common reference. From a symmetric start its passage times induce the optimal precedence. In the precedence model the best responses keep it under a delay condition (Proposition~\ref{prop:level0}(c)) that holds at every tight conflict point of the two-lane intersection. The main contributions are:
\begin{enumerate}
\item \emph{Symmetry and precedence.} Every symmetric precedence of a symmetric conflict is cyclic, and a feasible one exists unless a symmetry swaps the two agents at a point. Near symmetry every equivariant order rule switches, while the first-come-first-served precedence stays constant; the price of symmetry tells when every optimum breaks it.
\item \emph{Equivariant level-$k$ planning.} Uniform levels preserve the symmetry, and a safety-anchored level-0 predicts the first-come-first-served precedence from a symmetric start; each vehicle solves only its own problems, in real time at a few milliseconds per step, so the planner is scalable.
\item \emph{Controlled experiments.} From symmetric starts with 8 to 32 vehicles, in continuous traffic at seven real junctions and in closed loop with CARLA, changing one factor at a time: an order costs $81\%$ more delay when imposed at the conflict points and $45$--$91\%$ when it only ranks the planners, and order-ranked planners lock in crowded starts and in continuous traffic, while the uniform planner completes every run without collision or lock.
\end{enumerate}

Among the planners compared, the uniform planner is the only one that is real-time, decentralized and completes every run without a lock; it is faster than every order-based coordinator and the junction rules of SUMO~\cite{lopez2018sumo}, and within 1\% of heterogeneous levels and of ALGAMES~\cite{lecleach2022algames} where these are faster, which needs 42 times its computation.


\section{Related Work}
\label{sec:related}

\emph{Intersection coordination by ordering.} Autonomous intersection management reserves space--time cells in arrival order~\cite{dresner2008multiagent}, and prioritized planning plans the vehicles one after another around those of higher priority~\cite{cap2015prioritized}. Scheduling and optimal-control formulations fix a crossing sequence, for instance first-in-first-out at a control zone, and optimize the timing~\cite{ahn2018safety,malikopoulos2018decentralized}, and behavioral contracts assign precedence by rules with safety and, in sparse traffic, liveness guarantees~\cite{cai2023rules}. In all of these the decision is an order of the vehicles, imposed at the conflict points or on the sequence of planning, and no order can be symmetric (Theorem~\ref{thm:cycle}(c)).

\emph{Cyclic precedence.} Job-shop and conflict-point formulations take the order at each conflict zone as the decision variable~\cite{colombo2015least}; feasible selections are characterized by the acyclicity of a disjunctive graph~\cite{balas1969machine}, and such per-zone orders may be cyclic. Gr\'egoire showed that cyclic priority graphs can be executed without deadlock by three and four robots at an intersection~\cite{gregoire2014thesis}, and paths that never block one another under any timing are characterized through cyclic dependencies~\cite{okumura2023otimapp}. Roundabout maneuvers resolve conflicts among aircraft and planar vehicles~\cite{tomlin1998conflict,pallottino2007decentralized}, emerge in multi-agent reinforcement learning~\cite{pal2021emergent} and have been imposed on robot teams~\cite{lee2025merrygoround}. These works do not ask which coordination variables admit symmetric values. We show that cycles are the only symmetric option, and that a decentralized planner realizes them from an exactly symmetric start without training or an imposed rotation.

\begin{table}[t]
\centering
\begin{threeparttable}
\caption{Coordination by decision variable}
\label{tab:compare}
\footnotesize
\setlength{\tabcolsep}{1.6pt}
\begin{tabularx}{\columnwidth}{ll>{\centering\arraybackslash}X>{\centering\arraybackslash}X>{\centering\arraybackslash}X>{\centering\arraybackslash}X>{\centering\arraybackslash}X}
\toprule
Approach & Decision & Sym. & Cycl. & Dec. & Silent & RT\\
\midrule
Reservation~\cite{dresner2008multiagent} & order & no & no & no & no & yes\\
Prioritized~\cite{cap2015prioritized} & order & no & no & no & no & yes\\
Road rules~\cite{lopez2018sumo} & order, phase & no & no & yes & yes & yes\\
Job shop~\cite{colombo2015least} & per zone & -- & yes & no & no & --\\
Leader--foll.~\cite{li2022gametheoretic} & role per pair & no & no & yes & -- & --\\
Mixed level-$k$~\cite{li2018game} & depth & no & -- & yes & yes & yes\\
Traj.\ games~\cite{fridovichkeil2020ilqgames,lecleach2022algames} & joint equil. & yes$^*$ & yes$^*$ & no & -- & no$^*$\\
Opinion dyn.~\cite{martinez2025avocado} & side & no & -- & yes & yes & yes\\
\rowcolor{lightcyan}
\textbf{This work} & \textbf{per point} & \textbf{yes} & \textbf{yes} & \textbf{yes} & \textbf{yes} & \textbf{yes}\\
\bottomrule
\end{tabularx}
\begin{tablenotes}
\footnotesize
\item Sym.: the solution can be symmetric. Cycl.: a cyclic precedence can be a solution. Dec.: decentralized. Silent: no messages between agents. RT, real time: the step of every agent within the control period, agents computing in parallel. --: not addressed. $^*$Measured here with eight vehicles (Section~\ref{subsec:main}): both solvers keep $C_4$ and realize the cyclic precedence, at 0.82--2.75\,s per step against 0.134\,s.
\end{tablenotes}
\end{threeparttable}
\end{table}

\emph{Game-theoretic and level-$k$ planning.} Nash and Stackelberg formulations model vehicle interaction at intersections and merges~\cite{9781400,hang2020human}, and trajectory-game solvers compute their equilibria~\cite{fridovichkeil2020ilqgames,lecleach2022algames}, jointly for all agents: in real time for up to three~\cite{liu2023learning}, about 25 with potential-game structure~\cite{huang2026fast}, and more with GPU sampling~\cite{zhang2026denoising}. Level-$k$ reasoning gives tractable bounded-rationality approximations~\cite{li2018game,10094029}, also combined with Monte Carlo tree search~\cite{11130528,lin2026reconstructed}. Closest to ours, Li \emph{et al.}~\cite{li2022gametheoretic} let eight vehicles arrive simultaneously at a four-arm intersection; the cyclic precedence deadlocks their pairwise leader--follower model until random probing lets the vehicles cross one at a time. By Theorem~\ref{thm:cycle}(c) a symmetric leader--follower orientation is cyclic, and at the conflict points this cycle is executable and optimal. Offline-trained level-$k$ policies deadlock when all vehicles are at level~1~\cite{tian2022gametheoretic}. Our responses are optimal control problems against a level-0 that every vehicle computes identically (Proposition~\ref{prop:level0}). In these works symmetry is an obstacle, broken by roles, levels or randomization; we keep it, with one level for all vehicles.

\emph{Symmetry and deadlock.} Symmetry makes deadlock of control-barrier-function controllers stable~\cite{grover2020symmetry,grover2023before}; perturbations escape it~\cite{wang2017safety}. Velocity-obstacle methods resolve the ``reciprocal dance''~\cite{vandenberg2011reciprocal} by a side preference or right-hand rule~\cite{snape2011hybrid} or by opinion dynamics~\cite{martinez2025avocado}. In the precedence model, a symmetric solution exists unless a symmetry fixes a conflict point and swaps its two vehicles (Theorem~\ref{thm:cycle}(e)); a planner must then break the symmetry or avoid the conflict in space.

\emph{Equivariance.} Our tools come from equivariant dynamics~\cite{golubitsky2002symmetry} and Curie's principle that symmetric causes produce symmetric effects~\cite{curie1894symetrie}. Equivariant policies exploit task symmetries in multi-agent reinforcement learning~\cite{vanderpol2022multiagent}. Our tools are classical; new are the question, which coordination variables admit symmetric values and when these are optimal, and its closed-loop test from exactly symmetric starts (Table~\ref{tab:compare}).


\section{Preliminaries and Problem Statement}
\label{sec:problem}

\subsection{Agents and Conflict Points}
\label{subsec:vehicles}
\begin{figure}[t]
\centering
\includegraphics[width=\columnwidth]{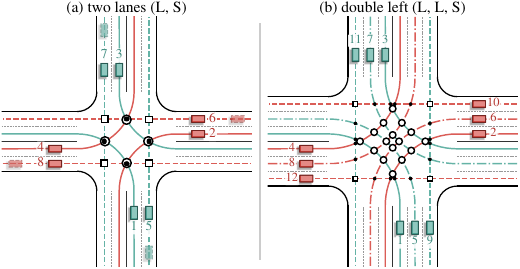}
\caption{The two layouts at the symmetric start, with reference paths and conflict points (left--left $\circ$, left--straight $\bullet$, straight--straight $\square$). (a)~Two lanes: left-turners 1--4, straight vehicles 5--8, 16 points; light: followers. (b)~Double left turns: left-turners 1--8, straight vehicles 9--12, 36 points.}
\label{fig:scenario}
\end{figure}

We consider $N$ agents in the set $\mathcal{V}=\{1,\dots,N\}$ whose paths cross; in this paper they are automated vehicles at an unsignalized four-arm intersection (Fig.~\ref{fig:scenario}). Agent $i$ has state $s_i=[x_i,y_i,v_i,\theta_i]^\top$ (planar position, speed and heading) and input $u_i=[a_i,\omega_i]^\top$ (longitudinal acceleration and yaw rate), and evolves according to the kinematic model
\begin{equation}
\label{eq:kin}
\dot x_i=v_i\cos\theta_i,\quad \dot y_i=v_i\sin\theta_i,\quad \dot v_i=a_i,\quad \dot\theta_i=\omega_i ,
\end{equation}
with $a_i\in[a_{\min},a_{\max}]$, $|\omega_i|\le\omega_{\max}$ and $v_i\in[0,v_{\max}]$. Each agent follows a fixed reference path $r_i$ (lane and turning movement) and may deviate laterally by at most $d_{\mathrm{lat}}$. The paths do not allow lane changes; agents yield by changing speed and by lateral offsets within the corridor. The joint state is $S=(s_1,\dots,s_N)\in\mathcal S$. We write $\mathcal B(s_i)\subset\mathbb R^2$ for the oriented rectangle occupied by agent $i$ in state $s_i$. Agents observe each other's current states and know each other's reference path and exit point, which the lane determines in our layouts; they exchange no plans or messages.

\subsection{Conflict Points and Precedence}
\label{subsec:precedence}
Two paths that cross define a \emph{conflict point}. We collect the crossing pairs in a conflict graph $G=(\mathcal{V},E)$ whose edge $e=\{i,j\}$ is the unique crossing of $r_i$ and $r_j$; following on a shared lane and merging are not conflict points of the model. With conflict zones of positive length, a first-come order by entry time can be cyclic and not executable, so the results below hold for point conflicts. Agent $i$ meets its conflict points $E_i$ in a fixed order $\prec_i$. Under free flow, alone on its path, from its initial speed at $a_{\max}$ up to $v_{\max}$ and at $v_{\max}$ thereafter, it reaches $e$ at time $\tau_i(e)$, which increases along $\prec_i$.

A \emph{precedence} (orientation) is a map $O:E\to\mathcal{V}$ with $O(e)\in e$, the agent that passes $e$ first. Coordination at the level of conflict points means choosing $O$ and the timing that realizes it. We evaluate precedences in the \emph{monotone-delay model}, a job-shop model with time lags~\cite{balas1969machine}. Agent $i$ passes $e\in E_i$ at
\begin{equation}
\label{eq:delay}
t_i(e)=\tau_i(e)+\delta_i(e),\quad 0\leq\delta_i(e)\leq\delta_i(e')\ \text{if } e\prec_i e',
\end{equation}
so it can only be later than in free flow and cannot recover time, and the precedence $O$ demands a clearance $\Delta$ at every conflict point,
\begin{equation}
\label{eq:clear}
t_{O(e)}(e)+\Delta\leq t_j(e),\qquad e=\{O(e),j\}\in E .
\end{equation}
$O$ is \emph{feasible} if \eqref{eq:delay}--\eqref{eq:clear} admit a solution. These are difference constraints, so their solutions are closed under the componentwise minimum, and a feasible $O$ has a least delay vector $\delta^O$ and a total delay
\begin{equation}
\label{eq:Jsum}
\Js(O)=\sum_{i\in\mathcal V}\delta^O_i(\lambda_i),
\end{equation}
where $\lambda_i$ is the last conflict point of $i$. Two facts are used. First, feasibility is a purely combinatorial property of $O$: it is the acyclicity of the associated disjunctive graph~\cite{balas1969machine} (Appendix~\ref{app:paths}), that is, the absence of a \emph{coherent cycle}, a cyclic sequence of conflict points $e_1\to e_2\to\cdots\to e_1$ in which the agent second at $e_m$ is first at $e_{m+1}$ and meets $e_m$ earlier on its path. Second, the per-point first-come-first-served precedence
\begin{equation}
\label{eq:F}
F(e)=\argmin_{u\in e}\tau_u(e)
\end{equation}
is always feasible (Lemma~\ref{lem:F}).

An orientation is induced by an \emph{order} of the agents (a priority list, a reservation queue, a crossing sequence) if and only if it is acyclic (take a topological order), so cyclic orientations are exactly the precedences that no order imposed at the conflict points can produce. A directed cycle among the agents does not make a precedence infeasible, since feasibility concerns the passages: $F$ is cyclic among the agents and acyclic among the passages.

\subsection{Symmetry}
\label{subsec:symmetry}
Let $\Gamma$ be a finite group acting on $\mathcal{V}$ by $i\mapsto\gamma i$, each $\gamma$ realized by a rigid motion $g_\gamma$ of the plane. For the four-arm intersection with identical arms, $\Gamma=C_4$ (rotations by multiples of $90^\circ$), and $\gamma$ maps the agent in a given lane of one arm to the agent in the same lane of the next arm. Our structural results use the instance only through $\Gamma$ and its action on agents and conflict points, so they also cover a three-arm junction ($\Gamma=C_3$) or a layout with only the $180^\circ$ rotation ($\Gamma=C_2$).

\begin{definition}[Symmetric instance]
\label{def:sym}
The instance is \emph{$\Gamma$-symmetric} if for every $\gamma\in\Gamma$:
(a) $g_\gamma r_i=r_{\gamma i}$ and the road is invariant under $g_\gamma$;
(b) $\{i,j\}\in E\Leftrightarrow\{\gamma i,\gamma j\}\in E$, and $e\prec_i e'\Leftrightarrow \gamma e\prec_{\gamma i}\gamma e'$;
(c) $\tau_{\gamma i}(\gamma e)=\tau_i(e)$;
(d) $g_\gamma\cdot s_i(0)=s_{\gamma i}(0)$, where $g_\gamma\cdot s=(R_\gamma[x,y]^\top,v,\theta+\vartheta_\gamma)$ and $R_\gamma$ is the rotation by $\vartheta_\gamma$ about the center.
\end{definition}

\begin{figure}[t]
\centering
\includegraphics[width=\columnwidth]{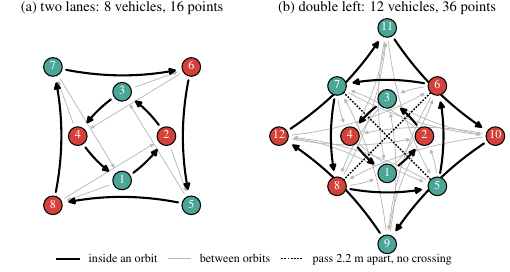}
\caption{Conflict graphs of the layouts of Fig.~\ref{fig:scenario} with the precedence $F$ (arc from the vehicle that passes first; black: inside an orbit, gray: between orbits). (a)~Two lanes. (b)~Double left turns; dotted: pairs that conflict at the center without crossing.}
\label{fig:graph}
\end{figure}

Rotating the whole scene by $\gamma$ gives the same scene with relabelled agents. $\Gamma$ acts on joint states and on precedences by
\begin{equation}
\label{eq:action}
(\gamma\cdot S)_{\gamma i}=g_\gamma\cdot s_i,\qquad (\gamma\cdot O)(\gamma e)=\gamma\,O(e),
\end{equation}
and $O$ is \emph{$\Gamma$-invariant} if $\gamma\cdot O=O$ for all $\gamma$. We write $\Inv$ for the invariant precedences and $\Feas$ for the feasible ones. A $\Gamma$-orbit is a set $\{\gamma i:\gamma\in\Gamma\}$; in Fig.~\ref{fig:graph} the orbits are the four left-turners and the four straight agents.

\subsection{Problem Statement}
\label{subsec:statement}
A \emph{decentralized policy} is a tuple $\mu=(\mu_1,\dots,\mu_N)$ of maps $\mu_i:\mathcal S\to\mathbb R^2$ with $u_i(t)=\mu_i(S(t))$. It is \emph{identity-free} if
\begin{equation}
\label{eq:idfree}
\mu_{\gamma i}(\gamma\cdot S)=\mu_i(S)\qquad\forall\,\gamma\in\Gamma,\ \forall\,S\in\mathcal S ,
\end{equation}
that is, two agents in rotated situations act alike, whatever their labels. If this holds only for $\gamma$ in a subgroup $\Gamma'\subseteq\Gamma$, we say \emph{identity-free on $\Gamma'$}. A policy may carry an internal memory, such as a warm start, if the memory is transported with $S$. Inputs are expressed in the agent frame, so they carry no rotation. An identity-free policy has no priorities, no roles and no tie-breaking by index. Let $\hat O_\mu$ denote the \emph{realized precedence}: $\hat O_\mu(e)$ is the agent of $e$ that passes $e$ first in the closed loop under $\mu$. For a $\Gamma$-symmetric instance we seek
\begin{subequations}
\label{eq:problem}
\begin{align}
\min_{\mu}\quad & \Js(\hat O_\mu) \label{eq:p-obj}\\
\text{s.t.}\quad & \hat O_\mu\in\Feas, \label{eq:p-feas}\\
& \mathcal B(s_i(t))\cap\mathcal B(s_j(t))=\emptyset\quad\forall\,t,\ \forall\,i\neq j, \label{eq:p-safe}\\
& \mu\ \text{decentralized and identity-free.} \label{eq:p-id}
\end{align}
\end{subequations}
Orders are hard to reconcile with \eqref{eq:p-id}: at a symmetric start an order-based coordinator must break ties by index. Constraint \eqref{eq:p-feas} holds for every run that satisfies Assumption~\ref{ass:pass} (Corollary~\ref{cor:closed}). Objective \eqref{eq:p-obj} scores who passes first; policies that realize the same precedence can still differ in timing, which Section~\ref{sec:exp} measures in closed loop.

\section{Symmetry and Precedence}
\label{sec:theory}
Short proofs follow the statements; the longer ones are in the Appendix. Except in Theorem~\ref{thm:cycle}(e), we assume that no two agents reach a conflict point at the same free-flow time ($\tau_i(e)\neq\tau_j(e)$).

\subsection{Symmetric Precedences}

\begin{lemma}[The precedence $F$ is feasible]
\label{lem:F}
The precedence $F$ is feasible for every clearance $\Delta$.
\end{lemma}

Delays inherit the symmetry. For a $\Gamma$-symmetric instance, the relabelling $\delta\mapsto\delta'$ with $\delta'_{\gamma i}(\gamma e)=\delta_i(e)$ maps the constraints \eqref{eq:delay}--\eqref{eq:clear} of $O$ one-to-one onto those of $\gamma\cdot O$, by Definition~\ref{def:sym}(b)--(c). It preserves the componentwise order, so $O$ is feasible iff $\gamma\cdot O$ is, and then
\begin{equation}
\label{eq:eqdelay}
\delta^{\gamma\cdot O}_{\gamma i}(\gamma e)=\delta^O_i(e),\qquad \Js(\gamma\cdot O)=\Js(O).
\end{equation}
Rotating a precedence relabels who waits, not how long.

\begin{theorem}[Symmetry forces cycles]
\label{thm:cycle}
Let the instance be $\Gamma$-symmetric.
\emph{(a)}~$F\in\Inv\cap\Feas$: a symmetric feasible precedence always exists.

\emph{(b)}~Let $W$ be a $\Gamma$-orbit. Every $O\in\Inv$, restricted to the conflicts inside $W$, is Eulerian: each agent of $W$ passes first at exactly as many of these conflict points as it passes second.

\emph{(c)}~If some orbit contains a conflict, every $O\in\Inv$ contains a directed cycle of agents. Hence no precedence induced by an order of agents is $\Gamma$-invariant, and no order of agents is itself $\Gamma$-invariant.

\emph{(d)}~For $O\in\Inv\cap\Feas$, agents in the same orbit incur identical least delays $\delta^O$.

\emph{(e)}~With ties allowed, $\Inv\cap\Feas\neq\emptyset$ if and only if no $\gamma\in\Gamma$ fixes a conflict point and exchanges its two agents.

\end{theorem}

Theorem~\ref{thm:cycle}(c) makes precise why symmetric conflicts are believed to require symmetry breaking. With $O_\pi$ the precedence induced by an order $\pi$,
\begin{equation}
\label{eq:noorder}
\{O_\pi:\ \pi\ \text{an order of}\ \mathcal V\}\ \cap\ \Inv=\emptyset ,
\end{equation}
so any method whose decision is an order cannot output a symmetric solution, whatever its objective. In Fig.~\ref{fig:graph}, $F$ restricted to each orbit is a directed four-cycle, and every agent satisfies $|\{e\in E_i:F(e)=i\}|=|\{e\in E_i:F(e)\neq i\}|=2$. Every vehicle gives way once and is given way once, so no vehicle is first and none is last.

\subsection{The Price of Symmetry}
\label{subsec:price}

\begin{definition}[Price of symmetry]
$\displaystyle\Psym=\min_{O\in\Inv\cap\Feas}\Js(O)-\min_{O\in\Feas}\Js(O)\ \geq 0.$
\end{definition}

\begin{proposition}[Symmetric and optimal precedences]
\label{prop:price}
Let the instance be $\Gamma$-symmetric.
\emph{(a)}~If the stabilizer of each conflict point fixes both of its agents (true in Fig.~\ref{fig:scenario}), then $|\Inv|=2^{|E/\Gamma|}$, where $E/\Gamma$ is the set of conflict-point orbits.

\emph{(b)}~The set of $\Js$-optimal precedences is $\Gamma$-invariant. If $\Psym>0$, every optimal precedence $O^\star$ has a proper stabilizer $\Gamma_{O^\star}\subsetneq\Gamma$, where $\Gamma_O=\{\gamma:\gamma\cdot O=O\}$, and its $|\Gamma|/|\Gamma_{O^\star}|\geq2$ images $\gamma\cdot O^\star$ are distinct and all optimal.

\end{proposition}
\begin{IEEEproof}
(a) An invariant $O$ is determined on each orbit of conflict points by its value at one representative $e$, through $O(\gamma e)=\gamma O(e)$. This is consistent iff every $\gamma$ fixing $e$ fixes $O(e)$, which holds for both choices when the stabilizer fixes both agents. A $\gamma$ swapping the two agents of $e$ would force $\tau_i(e)=\tau_j(e)$, which is excluded. (b) $\Js(\gamma\cdot O)=\Js(O)$ by \eqref{eq:eqdelay}, so the optimal set is $\Gamma$-invariant. If $\Gamma_{O^\star}=\Gamma$ then $O^\star\in\Inv$ and $\Psym=0$. The count follows from the orbit--stabilizer theorem.
\end{IEEEproof}

By \eqref{eq:eqdelay}, symmetry can be lost only through the discrete choice of precedence. Proposition~\ref{prop:price}(a) reduces the search from $2^{|E|}$ to $2^{|E/\Gamma|}$ candidates, and few of them are feasible:
\begin{equation}
\label{eq:counts2}
\begin{aligned}
\text{two lanes:}&\quad |\Inv|=2^4=16,&|\Inv\cap\Feas|&=3,\\
\text{double left:}&\quad |\Inv|=2^9=512,&|\Inv\cap\Feas|&=23.
\end{aligned}
\end{equation}
In both layouts $F$ is the best element of $\Inv\cap\Feas$. At $\Delta=1.44$\,s the other two cost 60\% and 80\% more in the first layout, and in the double-left intersection the next best costs about twice as much as $F$. Reversing the four-cycle inside an orbit, for instance, closes a coherent cycle, which no delays can execute (Appendix~\ref{app:paths}). Unless stated otherwise, $\Delta=1.44$\,s. We evaluate the clearances $\Delta=1.0$, $1.44$ and $2.0$\,s, which lie around the separation that the uniform planner realizes at the crossings of its trajectories, whose smallest value is about $1.1$\,s. Two regimes occur:
\begin{equation}
\label{eq:regimes}
\text{I:}\ \ \Psym=0,\ \ F\in\argmin_{O\in\Feas}\Js(O);\qquad \text{II:}\ \ \Psym>0 .
\end{equation}
In Regime~I, symmetric, fair and optimal coincide, so a planner that realizes $F$ needs no symmetry breaking. The two-lane intersection is in this regime at all three clearances, as an exact optimization over all orientations confirms, and the double-left intersection at $\Delta=1.0$\,s.
In Regime~II, every optimum breaks symmetry. In the double-left intersection $\Psym=0.63$\,s at $\Delta=1.44$\,s and $1.20$\,s at $\Delta=2.0$\,s, with the optimum computed exactly by mixed-integer linear programming over all orientations; it keeps only the $C_2$ subgroup and is unfair, with a delay spread of 2.1--2.4\,s within an orbit. Breaking the symmetry, e.g., by heterogeneous reasoning levels, may pay here; Section~\ref{subsec:lls} gives the closed-loop result and the lateral resolution that the model omits.
In words: with spread-out conflict points, taking turns around the center is fastest; with packed ones and a long clearance, letting one axis go first, as a traffic light does, can be cheaper.

\subsection{Orders and Precedences Near Symmetry}
\label{subsec:near}
Let the free-flow arrival times $\tau(S)$ depend continuously on the joint state, and let $\Gamma$ act faithfully on $\mathcal V$ and isometrically on states. An \emph{order rule} is a map $\pi:\mathcal G\to\mathfrak O(\mathcal V)$ from an open dense set of states (for example, those without ties in estimated arrival time) to the orders of the agents. It is \emph{equivariant} if
\begin{equation}
\label{eq:eqrule}
\pi(\gamma\cdot S)=\gamma\cdot\pi(S)\qquad\forall\,\gamma\in\Gamma,\ \forall\,S\in\mathcal G :
\end{equation}
the rule ignores the labels of the agents. First-come-first-served by estimated arrival and farthest-first are examples.

\begin{theorem}[Orders switch near symmetry]
\label{thm:near}
Let $S^\star$ be a $\Gamma$-invariant state of a $\Gamma$-symmetric instance.
\emph{(a)}~Every neighborhood of $S^\star$ contains states at which an equivariant order rule returns $|\Gamma|$ pairwise distinct orders. Hence $\pi$ has no continuous extension to $S^\star$, whatever tie-breaking is used there.

\emph{(b)}~If some orbit $W$ contains a conflict, every neighborhood of $S^\star$ also contains states at which the precedences induced by $\pi$ differ at a conflict point inside $W$.

\emph{(c)}~Let $\underline w=\min_{e=\{i,j\}}|\tau_i(e)-\tau_j(e)|>0$ at $S^\star$. Then $F$ is constant on $\{S:\|\tau(S)-\tau(S^\star)\|_\infty<\underline w/2\}$. If $F$ is the unique $\Js$-optimal precedence at $S^\star$, it remains the unique optimum on a neighborhood of $S^\star$.

\emph{(d)}~Let the rule observe $S^\star$ through i.i.d.\ noise, $S_t\in\mathcal G$, with a $\Gamma$-invariant law. Then
\begin{equation}
\label{eq:switch}
\Pr\big[\pi(S_{t+1})\neq\pi(S_t)\big]\geq1-\frac{1}{|\Gamma|},
\end{equation}
and the bound is attained. If some orbit contains a conflict, the precedence induced by $\pi$ changes with probability at least $1/2$, and this bound is attained for four left-turners (Appendix~\ref{app:proofs}). If $\|\tau(S_t)-\tau(S^\star)\|_\infty<\underline w/2$ almost surely, then $F$ never changes.

\end{theorem}

\begin{figure}[t]
\centering
\begin{tikzpicture}[x=1cm,y=1cm,font=\footnotesize]
 \def\R{1.2}
 \fill[vehSN!45] (0,0)--(\R,0) arc (0:90:\R)--cycle;
 \fill[vehEW!40] (0,0)--(0,\R) arc (90:180:\R)--cycle;
 \fill[vehSN!45] (0,0)--(-\R,0) arc (180:270:\R)--cycle;
 \fill[vehEW!40] (0,0)--(0,-\R) arc (270:360:\R)--cycle;
 \draw (0,0) circle (\R); \draw (-\R,0)--(\R,0) (0,-\R)--(0,\R);
 \node at (0.6,0.55) {$1234$}; \node at (-0.6,0.55) {$2341$}; \node at (-0.6,-0.55) {$3412$}; \node at (0.6,-0.55) {$4123$};
 \fill (0,0) circle (2.3pt); \node[anchor=south west,inner sep=1.5pt,fill=white,fill opacity=.75,text opacity=1] at (0.02,0.02) {$S^\star$};
 \node[anchor=north,align=center] at (0,-1.28) {(a) an order: rotated copies meet\\at $S^\star$, so it switches};
 \begin{scope}[shift={(4.35,0)}]
  \fill[lightcyan] (0,0) circle (\R); \draw (0,0) circle (\R);
  \draw[densely dashed] (0,0) circle (0.72);
  \fill (0,0) circle (2.3pt); \node[anchor=south west,inner sep=1.5pt] at (0.02,0.02) {$S^\star$};
  \node at (0,0.95) {$F$};  \node at (0,-0.95) {$F$}; \node at (-0.96,0) {$F$}; \node at (0.96,0) {$F$};
  \draw[<->] (0,0)--(-0.51,-0.51); \node[anchor=north east,inner sep=1pt] at (-0.1,-0.2) {$\frac{\underline w}{2}$};
  \node[anchor=north,align=center] at (0,-1.28) {(b) the precedence: one value\\around $S^\star$, no switch};
 \end{scope}
\end{tikzpicture}
\caption{States near a symmetric state $S^\star$. (a)~An equivariant order rule: each sector is a different order, and the rotated orders meet at $S^\star$. (b)~The precedence $F$ is one value on a neighborhood of $S^\star$ (Theorem~\ref{thm:near}).}
\label{fig:near}
\end{figure}

With $\Gamma=C_4$ and independent observation noise around $S^\star$, by \eqref{eq:switch}, an order rule switches at least three steps out of four (Fig.~\ref{fig:near}). The radius in (c) is tight: offsets of $\underline w/2$ on the pair that attains $\underline w$ produce a tie. A rule with commitment switches less often, but by (a) the order it commits to is still discontinuous in the state at commitment. Section~\ref{subsec:mc} measures both effects in closed loop. In Fig.~\ref{fig:scenario}(a) at $\Delta=1.44$\,s,
\begin{equation}
\label{eq:nearnum}
\underline w=0.62\,\text{s},\qquad \min_{O\neq F}\Js(O)-\Js(F)=0.79\,\text{s}.
\end{equation}
$F$ stays constant for all start offsets up to $1$\,m in distance and $1$\,km/h in speed per agent, and in 200 random instances with such offsets it remained the unique optimum, with the best order at least 63\% more costly.

\subsection{Equivariant Level-\texorpdfstring{$k$}{k} Planning}

Let $\Phi_{\mathbf k}$ denote one receding-horizon step of the level-$k$ planner of Section~\ref{sec:method}, with level assignment $\mathbf k=(k_1,\dots,k_N)$, and let $\Gamma$ act on joint states by \eqref{eq:action}. A step also depends on the previous plans through the warm start; we write $\Phi_{\mathbf k}(S)$ with these plans transported along with $S$, which holds by induction from an invariant initialization.

\begin{assumption}[Invariance]
\label{ass:inv}
The instance is $\Gamma$-symmetric, all agents share one cost function $J$, and for every rigid motion $g$ of the plane, every trajectory $\xi_i$ and every multiset $\Xi_{-i}$ of predicted trajectories of the others,
\begin{subequations}
\label{eq:inv}
\begin{align}
J\big(g\cdot\xi_i\,\big|\,g\cdot\Xi_{-i};\,g\,r_i\big)&=J\big(\xi_i\,\big|\,\Xi_{-i};\,r_i\big), \label{eq:inv-cost}\\
\mathcal S\big(g\cdot P,\,g\cdot w\big)&=g\cdot\mathcal S(P,w), \label{eq:inv-solver}
\end{align}
\end{subequations}
where $\mathcal S(P,w)$ is the solution that the deterministic solver returns for problem $P$ from the warm start $w$, and $g$ acts on problems and trajectories pointwise.
\end{assumption}

The symmetry of the instance and \eqref{eq:inv-cost} hold by construction (Section~\ref{subsec:ocp}): the cost depends on the others only through the multiset of their predicted trajectories and through distances, tangent angles and speeds. Condition \eqref{eq:inv-solver} asks the solver to return corresponding local solutions; our implementation does so to solver tolerance, and Section~\ref{subsec:main} measures the deviation.

\begin{proposition}[Closed-loop symmetry]
\label{prop:eq}
\emph{(a)}~Let $\mu$ be deterministic and identity-free on $\Gamma'\subseteq\Gamma$. From a $\Gamma'$-invariant initial state, the closed-loop trajectory, the passage times at the conflict points and the realized precedence are $\Gamma'$-invariant, and agents in the same $\Gamma'$-orbit incur identical delays.

\emph{(b)}~Let $\Gamma_{\mathbf k}=\{\gamma\in\Gamma: k_{\gamma i}=k_i\ \forall i\}$. Under Assumption~\ref{ass:inv},
\begin{equation}
\label{eq:equiv}
\Phi_{\mathbf k}(\gamma\cdot S)=\gamma\cdot\Phi_{\mathbf k}(S)\qquad\forall\,\gamma\in\Gamma_{\mathbf k},\ \forall\,S,
\end{equation}
so the level-$k$ planner is identity-free on $\Gamma_{\mathbf k}$.

\end{proposition}

Part~(a) uses only determinism and \eqref{eq:idfree}, so it covers planners, optimization-based controllers and learned policies with shared parameters. Part~(b) shows that the level-$k$ planner is one instance.

Uniform levels give $\Gamma_{\mathbf k}=C_4$, so the realized precedence is $C_4$-invariant and, by Theorem~\ref{thm:cycle}(c), cyclic. The level assignment $\mathbf k=[2,1,2,1]$ on each orbit gives $\Gamma_{\mathbf k}=C_2$: the closed loop keeps at least the $180^\circ$ symmetry and may lose the $90^\circ$ one, and no cycle is forced, because each $C_2$ orbit consists of two agents on opposite arms, which do not conflict in Fig.~\ref{fig:scenario}(a).

\section{Uniform-Level Planning with a Safety-Anchored Level-0}
\label{sec:method}

\subsection{Level-0 as a Common Reference}
\label{subsec:level0}
Level-0 is an initialization that every agent computes. Agent $i$ plans a collision-free trajectory $\xi^{(0)}_i$ against the others held at their current states over the horizon (Section~\ref{subsec:abl} compares a constant-velocity prediction). We call it safety-anchored because each plan avoids the others' current footprints, as in~\cite{lin2026reconstructed}; it is a reference, not a safety guarantee. Each $\xi^{(0)}_j$ is a function of the observed state alone, so the level-0 plans form a map
\begin{equation}
\label{eq:ref}
\mathcal R:\ S\mapsto\big(\xi^{(0)}_1,\dots,\xi^{(0)}_N\big),
\end{equation}
which every agent evaluates identically. This \emph{common reference} is shared without communication. At the start of a crossing the frozen neighbors stand on their own arms, outside the conflict zone, so each level-0 plan is close to free flow. Proposition~\ref{prop:level0} states what this reference implies in the precedence model of Section~\ref{subsec:precedence}. There a plan of agent $i$ is a vector of passage times $t_i$ that satisfies \eqref{eq:delay}, and at level $\ell\geq1$ agent $i$ chooses the earliest plan that keeps the clearance from the level-$(\ell-1)$ plans of the others, in either order:
\begin{equation}
\label{eq:levelmodel}
\begin{aligned}
t^{(\ell)}_i=\min&\big\{t_i \text{ satisfying \eqref{eq:delay}}:\\
&|t_i(e)-t^{(\ell-1)}_j(e)|\geq\Delta\ \ \forall e=\{i,j\}\in E_i\big\}.
\end{aligned}
\end{equation} With the free-flow gap $w_e=|\tau_i(e)-\tau_j(e)|$, we split the conflict points into the \emph{tight} and \emph{separable} ones,
\begin{equation}
\label{eq:tight}
E^{\mathrm t}=\{e\in E: w_e<\Delta\},\qquad E^{\mathrm s}=E\setminus E^{\mathrm t},
\end{equation}
write $e^-$ for the point that precedes $e$ on the path of the agent considered, and denote the precedence predicted at level $\ell$ by
\begin{equation}
\label{eq:Pl}
P_\ell(e)=\argmin_{u\in e}\ t^{(\ell)}_u(e).
\end{equation}

\begin{proposition}[What the reference predicts]
\label{prop:level0}
In the precedence model:
\emph{(a)}~The earliest plan at level $\ell\geq1$ exists and is the componentwise least admissible plan.

\emph{(b)}~If no frozen neighbor lies on the remaining path of another agent, as at the start of a crossing, the level-0 plans are free flow, $t^{(0)}=\tau$, and the precedence they predict is $F$.

\emph{(c)}~Under the hypothesis of (b), let $e=\{i,j\}$ with $F(e)=i$, and let $\bar\delta_v=\delta^{(1)}_v(e^-)$ be the level-1 delay of $v\in e$ at its point before $e$ ($0$ if $e$ is its first point). If $e$ is separable and $\bar\delta_i\leq w_e-\Delta$, the level-1 plans pass $e$ in the order of $F$. If $e$ is tight, both level-1 plans yield to the other's reference, $t^{(1)}_i(e)\geq\tau_j(e)+\Delta$ and $t^{(1)}_j(e)\geq\tau_i(e)+\Delta$, and they pass $e$ in the order of $F$ if and only if $\bar\delta_j>\max\{\Delta,\ \bar\delta_i-w_e\}$.

\end{proposition}

Part (c) gives a sufficient condition at separable points and the exact condition at tight points for the level-1 plans to keep the order of $F$. The level-1 plans need not be mutually separated; $P_\ell$ records only their order.

In the two-lane intersection these conditions hold at every tight point, and $F$ has the following structure. Let $\mathcal L_i=\{e\in E_i:F(e)=i\}$ and $\mathcal Y_i=E_i\setminus\mathcal L_i$ be the points that agent $i$ leads and yields under $F$. We say that $F$ is \emph{lead-before-yield} if
\begin{equation}
\label{eq:ly}
e\prec_i e'\qquad\forall\,i\in\mathcal V,\ \forall\,e\in\mathcal L_i,\ \forall\,e'\in\mathcal Y_i .
\end{equation}
Under \eqref{eq:ly} a conflict point lies early on the path of the agent that passes it first and late on the path of the other, which has yielded at its earlier points before it arrives. In Fig.~\ref{fig:scenario}(a), \eqref{eq:ly} holds with $|\mathcal L_i|=|\mathcal Y_i|=2$, and
\begin{equation}
\label{eq:counts}
|E^{\mathrm t}|=8,12,16 \;\text{at}\; \Delta=1.0,1.44,2.0\,\text{s},\; P_1=P_2=F,
\end{equation}
with the condition of (c) satisfied at every $e\in E^{\mathrm t}$. The model omits the soft collision cost, the lateral freedom and the receding horizon of the planner. Corollary~\ref{cor:closed} below bounds what the closed loop can realize, and Section~\ref{sec:exp} measures the realized precedence.

Let $p_e$ be the position of $e$. In a run, the passage time of agent $u$ and the realized precedence are
\begin{equation}
\label{eq:realized}
\hat t_u(e)=\argmin_{t}\ \|p_u(t)-p_e\|,\;\; \hat O(e)=\argmin_{u\in e}\ \hat t_u(e),
\end{equation}
with the earliest minimizer. The realized precedence is well defined under the following assumption, which every run of Section~\ref{sec:exp} satisfies.

\begin{assumption}[Single passage]
\label{ass:pass}
In every run, each agent $i$ passes each of its conflict points once and in the order $\prec_i$ of its path, and the two agents of a conflict point $e=\{i,j\}$ pass it at distinct times, $\hat t_i(e)\neq\hat t_j(e)$.
\end{assumption}

\begin{corollary}[Closed-loop precedence from a symmetric start]
\label{cor:closed}
Under Assumption~\ref{ass:pass}, for any deterministic identity-free policy and a $\Gamma$-invariant initial state, the precedence realized by any run lies in $\Inv\cap\Feas$, and it is cyclic if some orbit contains a conflict. In Fig.~\ref{fig:scenario}(a) this set consists of the three precedences of Section~\ref{subsec:price}. If $\Psym>0$, no such policy realizes a $\Js$-optimal precedence.
\end{corollary}
\begin{IEEEproof}
Invariance is Proposition~\ref{prop:eq}(a), and the cycle is Theorem~\ref{thm:cycle}(c). If $\Psym>0$, no optimum lies in $\Inv$. If the realized precedence $O$ had a coherent cycle $e_1\to e_2\to\cdots$ (Section~\ref{subsec:precedence}), the agent that passes $e_{m+1}$ first passes $e_m$ second and earlier on its path, so the first passage time strictly increases along the cycle, a contradiction.
\end{IEEEproof}
In both layouts the reference thus points to the best of the precedences that a symmetric closed loop can realize.

\subsection{Level-\texorpdfstring{$k$}{k} Recursion}
For $\ell=1,\dots,k_i$, agent $i$ computes
\begin{equation}
\label{eq:levelk}
\xi^{(\ell)}_i=\argmin_{\xi_i}\; J_i\big(\xi_i \,\big|\, \{\xi^{(\ell-1)}_j\}_{j\neq i}\big)\quad\text{s.t. \eqref{eq:ocp_con}--\eqref{eq:ocp_lane}},
\end{equation}
i.e., a best response to the others' level-$(\ell-1)$ predictions. Writing $\mathcal H_{\mathbf k}$ for this recursion and $\mathcal E$ for the execution of the first step of each plan, one step of the closed loop is the composition
\begin{equation}
\label{eq:compose}
\Phi_{\mathbf k}=\mathcal E\circ\mathcal H_{\mathbf k}\circ\mathcal R .
\end{equation} All agents of one level use only the predictions of the previous level, and an agent with $k_j<\ell$ is represented by its own highest plan. The recursion is finite and is not iterated to an equilibrium. Algorithm~\ref{alg:step} is the step that one vehicle runs. Everything it uses is observed or computed by itself: its memory holds only its own last plan and the level-0 plans it computed for its neighbors, a newly observed neighbor is initialized at its observed state, and a neighbor's route follows from its lane (Section~\ref{subsec:vehicles}); no plan is exchanged. The neighbors are listed in a canonical order in the vehicle's own frame, so that rotated vehicles solve identical problems, also in floating point. We call the planner \emph{uniform} if $k_i\equiv k$ and \emph{heterogeneous} otherwise. Heterogeneous assignments, such as a fixed alternation by approach axis, are the symmetry-breaking device whose effect we isolate.

\begin{algorithm}[t]
\caption{One planning step of vehicle $i$, run by every vehicle on its own}
\label{alg:step}
\begin{algorithmic}[1]
\Require own state $s_i$, observed neighbor states $\hat s_j$, level $k_i$; memory $\mathcal M_i$: own previous plan $\xi^{\mathrm{prev}}_i$ and, for every neighbor seen at the previous step, the level-0 plan $\bar\xi_j$ that $i$ computed for it
\Ensure input $u_i$ applied over one step; updated $\mathcal M_i$
\State $\mathcal N_i\gets$ the $K$ nearest vehicles within $R_{\mathrm{nb}}$, in canonical order in the frame of $i$\Comment{all others at symmetric starts}
\For{$j\in\mathcal N_i\cup\{i\}$} \Comment{level-0: $\mathcal R(\hat S)$ in \eqref{eq:ref}}
\State $r_j\gets$ route of the lane that $j$ occupies
\State $w_j\gets\bar\xi_j$ shifted by one step if $j\in\mathcal M_i$, else $\hat s_j$ held constant with zero input \Comment{new neighbor}
\State $\xi^{(0)}_j\gets$ solve~\eqref{eq:ocp} for $j$ on $r_j$, others frozen at $\hat S$; warm start $w_j$
\EndFor
\For{$\ell=1,\dots,k_i-1$} \Comment{predicted neighbor levels}
\For{$j\in\mathcal N_i$}
\State $\xi^{(\ell)}_j\gets$ solve~\eqref{eq:ocp} for $j$ against $\{\xi^{(\ell-1)}_m\}_{m\neq j}$; warm start $\xi^{(\ell-1)}_j$
\EndFor
\EndFor
\State $\xi^{(k_i)}_i\gets$ solve~\eqref{eq:ocp} against $\{\xi^{(\min(k_i-1,k_j))}_j\}_{j\in\mathcal N_i}$; warm start $\xi^{(k_i-1)}_i$
\State apply the first input of $\xi^{(k_i)}_i$; $\mathcal M_i\gets\{\xi^{(k_i)}_i\}\cup\{\xi^{(0)}_j\}_{j\in\mathcal N_i}$
\end{algorithmic}
\end{algorithm}

\subsection{Optimal Control Problem}
\label{subsec:ocp}
Each problem~\eqref{eq:levelk} is a finite-horizon optimal control problem over $T=2$\,s, solved numerically:
\begin{subequations}
\label{eq:ocp}
\begin{align}
\min_{\xi_i}\quad & J_i=\int_0^{T}\big(c^{\mathrm{veh}}_{i}+c^{\mathrm{road}}_{i}+c^{\mathrm{prog}}_{i}+c^{\mathrm{eff}}_{i}\big)\,\mathrm dt \label{eq:ocp_cost}\\
\text{s.t.}\quad & \eqref{eq:kin},\quad 0\le v\le v_{\max}, \label{eq:ocp_con}\\
& a_{\min}\le a\le a_{\max},\quad |\omega|\le\omega_{\max}, \label{eq:ocp_in}\\
& d(p_{i},r_i)\le d_{\mathrm{lat}},\quad \cos(\theta_{i}-\theta^{r}_{i})\ge\cos\theta_{\max}. \label{eq:ocp_lane}
\end{align}
\end{subequations}
The inter-agent term $c^{\mathrm{veh}}_{i}=\sum_{j\neq i}\phi\big(D_{ij}-d_{\mathrm{safe}}\big)$ is a smooth barrier $\phi$ on the smallest distance $D_{ij}$ between the centers of the three circles that cover the footprint of $i$ and those of the predicted neighbor $j$. $c^{\mathrm{road}}_i$ penalizes leaving the drivable area, $c^{\mathrm{prog}}_i$ rewards speed and progress along $r_i$ towards its exit point $p^{\mathrm g}_i$, and $c^{\mathrm{eff}}_i$ penalizes input effort. In \eqref{eq:ocp_lane}, $\theta^{r}_{i}$ is the tangent angle of $r_i$ and the last two constraints keep the agent in its lane and forbid heading reversal. Bounded slacks on these constraints preserve solvability, so the limits of Section~\ref{subsec:vehicles} are soft in the planner; in the eight- and twelve-agent runs the executed inputs exceed them by at most $0.06$\,m/s$^2$ and $0.5^\circ$/s. All weights and limits are identical for every agent. The cost~\eqref{eq:ocp_cost} depends on the neighbors only through distances to the circles of their predicted footprints, summed over neighbors, so \eqref{eq:inv-cost} holds (term by term in Appendix~\ref{app:terms}). Safety of the executed trajectories is checked a posteriori with the separating axis theorem.

Uniform levels satisfy \eqref{eq:idfree}. If $F$ is $\Js$-optimal, then by Corollary~\ref{cor:closed} a uniform planner that realizes $F$ attains the optimum of \eqref{eq:p-obj}. Problem~\eqref{eq:p-obj} is thus a criterion for who passes first, not for the closed-loop timing, which Section~\ref{sec:exp} measures. Proposition~\ref{prop:level0} shows that the reference predicts $F$; that the uniform planner realizes it, with \eqref{eq:p-safe} on the executed trajectories, is shown in Section~\ref{sec:exp}.


\section{Experimental Evaluation}
\label{sec:exp}
A video in the multimedia attachment shows the 32-vehicle start, the continuous traffic through the seven junctions and the closed-loop runs in CARLA.

\begin{figure}[t]
\centering
\includegraphics[width=\columnwidth]{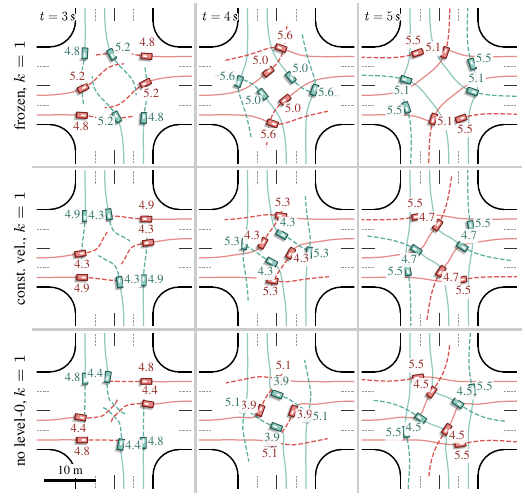}
\caption{Level-0 ablation: closed-loop crossings of eight vehicles from the perfectly symmetric start (uniform $k=1$), at $t=3$, $4$ and $5$\,s, with past (solid) and planned (dashed) trajectories; the number next to each vehicle is its speed in m/s. S--N vehicles teal, E--W vehicles red. Top: frozen neighbors (ours). Middle: constant-velocity neighbors. Bottom: no level-0 planning.}
\label{fig:l0}
\end{figure}

\subsection{Setup and Metrics}
\label{subsec:setup}
All eight vehicles of Fig.~\ref{fig:scenario}(a) start $18$\,m from the center line at $9$\,km/h (the followers, used in Section~\ref{subsec:scale}, at $28$\,m), so the initial state is exactly $C_4$-invariant. Lanes are $3.75$\,m wide and vehicles are $3.2\times1.6$\,m rectangles, with $v_{\max}=20$\,km/h, $[a_{\min},a_{\max}]=[-4.0,\,4.5]$\,m/s$^2$, $\omega_{\max}=120^\circ$/s, $d_{\mathrm{lat}}=2.5$\,m, $\theta_{\max}=90^\circ$ and $d_{\mathrm{safe}}=2.58$\,m, twice the radius $1.6/\sqrt2$\,m of the covering circles plus a fifth of the width; the planner uses a $2$\,s horizon and a $0.134$\,s step. The planner is deterministic, so each configuration is run once. All planners share the optimal control problem of Section~\ref{subsec:ocp} and, unless stated otherwise, observe exact states, and every comparison changes one factor at a time. Besides uniform levels, we use three assignments that give one level to each arm (S, E, N, W): A $=[2,1,2,1]$ and B $=[1,2,1,2]$ alternate by axis, and D $=[2,1,1,1]$ raises only the south arm. We record collisions, i.e., overlaps of the vehicle rectangles, the smallest center distance $d_{\min}$, and locks: a run \emph{locks} when a vehicle inside the intersection stays below $0.05$\,m/s for 40 steps. We compare the realized precedence \eqref{eq:realized} with $F$. The delay of vehicle $i$ is
\begin{equation}
\label{eq:delaymetric}
\hat\delta_i=t^{\mathrm{out}}_i-T^{\mathrm{free}}_i\big(s^{\mathrm{out}}_i\big),
\end{equation}
where $t^{\mathrm{out}}_i$ is the time at which vehicle $i$ leaves the box $|x|,|y|\le12.5$\,m, $s^{\mathrm{out}}_i$ the distance traveled by then, and $T^{\mathrm{free}}_i(s)$ the free-flow time of Section~\ref{subsec:precedence} to travel $s$. We report the total delay $\Js=\sum_i\hat\delta_i$, the measured counterpart of \eqref{eq:Jsum}, the maximum delay $J_{\max}=\max_i\hat\delta_i$, the fairness, i.e., the largest delay difference between two vehicles of the same orbit, the time $T_{\mathrm{all}}$ at which the last vehicle is 28\,m past the center, the mean speed $\bar v$, and the symmetry errors
\begin{equation}
\label{eq:symerr}
\varepsilon_\gamma=\max_{t}\,\max_{i\in\mathcal V}\big\|g_\gamma\cdot s_i(t)-s_{\gamma i}(t)\big\|_\infty
\end{equation}
for $\gamma=90^\circ$ ($C_4$) and $180^\circ$ ($C_2$), with positions in m, speeds in m/s and headings in rad.

\emph{Real-time computation.} We solve each optimal control problem with acados~\cite{verschueren2022acados}, warm-started from the previous plan, on one core of an AMD Ryzen~9 9950X3D. A vehicle needs $k+1$ sequential solves when its lower-level solves run in parallel, about $8$\,ms on average for $k=1$ and $4.0$\,ms in continuous traffic against its seven nearest vehicles (Section~\ref{subsec:stream}), well below the step of $0.134$\,s. Computed in sequence, a closed-loop step of all eight vehicles takes $0.065$\,s on average.

\begin{figure}[t]
\centering
\begin{tikzpicture}
\begin{axis}[xbar stacked, bar width=7pt, scale only axis, width=0.66\columnwidth, height=4.3cm,
  xmin=0, xmax=12, ymin=-0.6, ymax=8.6, ytick={0,1,2,3,4,5,6,7,8}, yticklabels={{no level-0, $k=1$},{c.v.\ level-0, A},{c.v.\ level-0, $k=1$},{FCFS reserv.},{prioritized},{levels B},{levels A},{uniform $k=2$},{uniform $k=1$}},
  yticklabel pos=right, xlabel={delay (s), one segment per vehicle}, xtick={0,2,...,14}, ticklabel style={font=\footnotesize},
  xlabel style={font=\footnotesize}, axis x line*=bottom, axis y line*=right, y axis line style={draw=none}, ytick style={draw=none},
  xmajorgrids, grid style={black!12},
  legend style={font=\scriptsize, at={(0.99,0.99)}, anchor=north east, legend columns=1, draw=none,
    row sep=-1pt}, legend cell align=left]
\addplot[fill=vehSN, draw=black, line width=0.25pt] coordinates {(0.833,8) (0.960,7) (0.986,6) (0.874,5) (1.292,4) (1.384,3) (1.298,2) (1.262,1) (1.517,0)};
\addlegendentry{left, S--N}
\addplot[fill=vehEW, draw=black, line width=0.25pt] coordinates {(0.833,8) (0.960,7) (0.874,6) (0.986,5) (1.201,4) (1.287,3) (1.298,2) (1.252,1) (1.517,0)};
\addlegendentry{left, E--W}
\addplot[fill=vehSN, draw=black, line width=0.25pt, forget plot] coordinates {(0.833,8) (0.960,7) (0.986,6) (0.874,5) (1.171,4) (1.257,3) (1.298,2) (1.262,1) (1.517,0)};
\addplot[fill=vehEW, draw=black, line width=0.25pt, forget plot] coordinates {(0.833,8) (0.960,7) (0.874,6) (0.986,5) (1.162,4) (1.248,3) (1.298,2) (1.252,1) (1.517,0)};
\addplot[fill=vehSN!40, draw=black, line width=0.25pt] coordinates {(0.704,8) (0.727,7) (0.710,6) (0.750,5) (1.024,4) (0.972,3) (0.766,2) (0.789,1) (0.791,0)};
\addlegendentry{straight, S--N}
\addplot[fill=vehEW!40, draw=black, line width=0.25pt] coordinates {(0.704,8) (0.727,7) (0.750,6) (0.710,5) (1.017,4) (0.963,3) (0.766,2) (0.780,1) (0.791,0)};
\addlegendentry{straight, E--W}
\addplot[fill=vehSN!40, draw=black, line width=0.25pt, forget plot] coordinates {(0.704,8) (0.727,7) (0.710,6) (0.750,5) (1.012,4) (0.956,3) (0.766,2) (0.789,1) (0.791,0)};
\addplot[fill=vehEW!40, draw=black, line width=0.25pt, forget plot] coordinates {(0.704,8) (0.727,7) (0.750,6) (0.710,5) (1.027,4) (0.980,3) (0.766,2) (0.780,1) (0.791,0)};
\node[anchor=west, font=\scriptsize, inner sep=1.5pt] at (axis cs:6.149,8) {6.15};
\node[anchor=west, font=\scriptsize, inner sep=1.5pt] at (axis cs:6.744,7) {6.74};
\node[anchor=west, font=\scriptsize, inner sep=1.5pt] at (axis cs:6.640,6) {6.64};
\node[anchor=west, font=\scriptsize, inner sep=1.5pt] at (axis cs:6.640,5) {6.64};
\node[anchor=west, font=\scriptsize, inner sep=1.5pt] at (axis cs:8.906,4) {8.91};
\node[anchor=west, font=\scriptsize, inner sep=1.5pt] at (axis cs:9.048,3) {9.05};
\node[anchor=west, font=\scriptsize, inner sep=1.5pt] at (axis cs:8.256,2) {8.26};
\node[anchor=west, font=\scriptsize, inner sep=1.5pt] at (axis cs:8.166,1) {8.17};
\node[anchor=west, font=\scriptsize, inner sep=1.5pt] at (axis cs:9.230,0) {9.23};
\draw[black!50, densely dashed] (axis cs:0,2.5) -- (axis cs:16.2,2.5);
\end{axis}
\end{tikzpicture}
\caption{Delays of the eight vehicles from the symmetric start: one bar per configuration, one segment per vehicle (dark: left-turners; light: straight vehicles; teal: S--N; red: E--W), so that bar length is $\Js$ (s). Under uniform levels the four segments of an orbit are equal. c.v.: constant-velocity level-0.}
\label{fig:delay}
\end{figure}
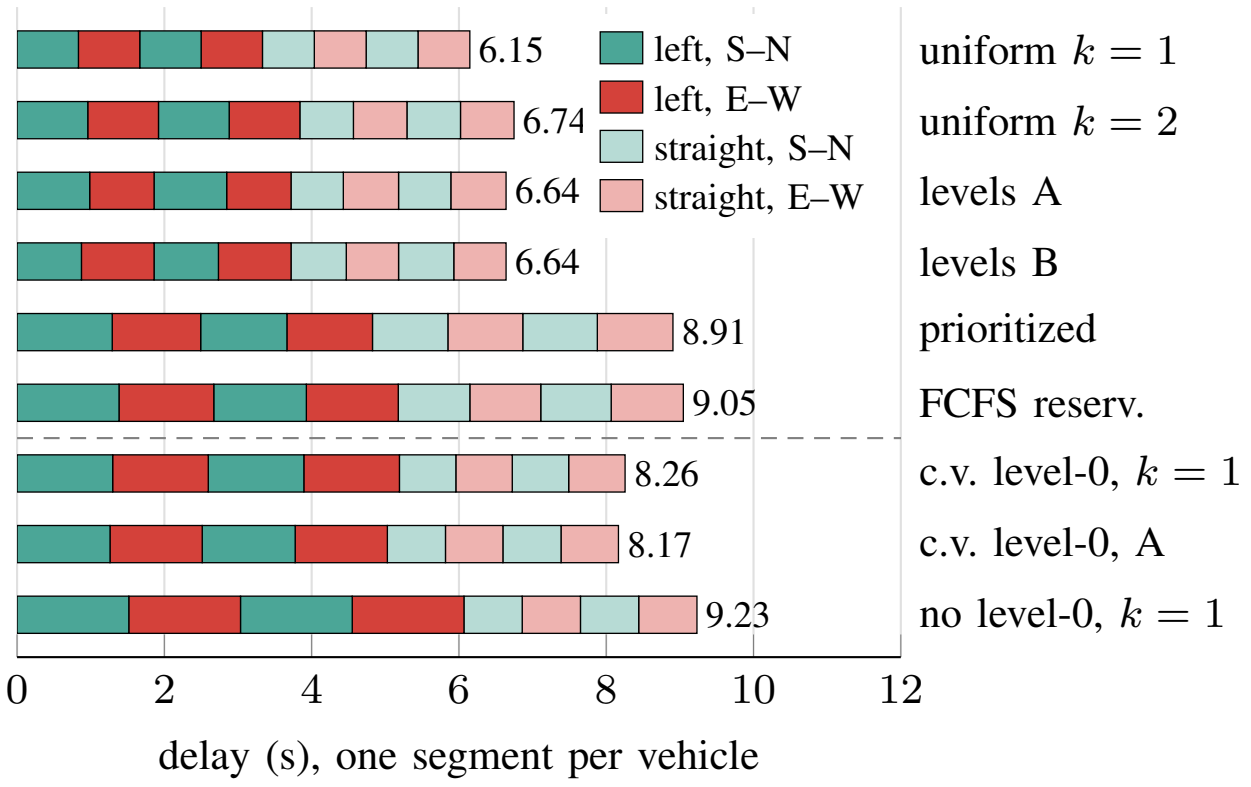

\subsection{Eight Vehicles from a Symmetric Start}
\label{subsec:main}\label{subsec:abl}
We compare uniform levels, heterogeneous levels, order-based coordinators and three level-0 references from the same perfectly symmetric start.

\begin{figure*}[t]
\centering
\includegraphics[width=\textwidth]{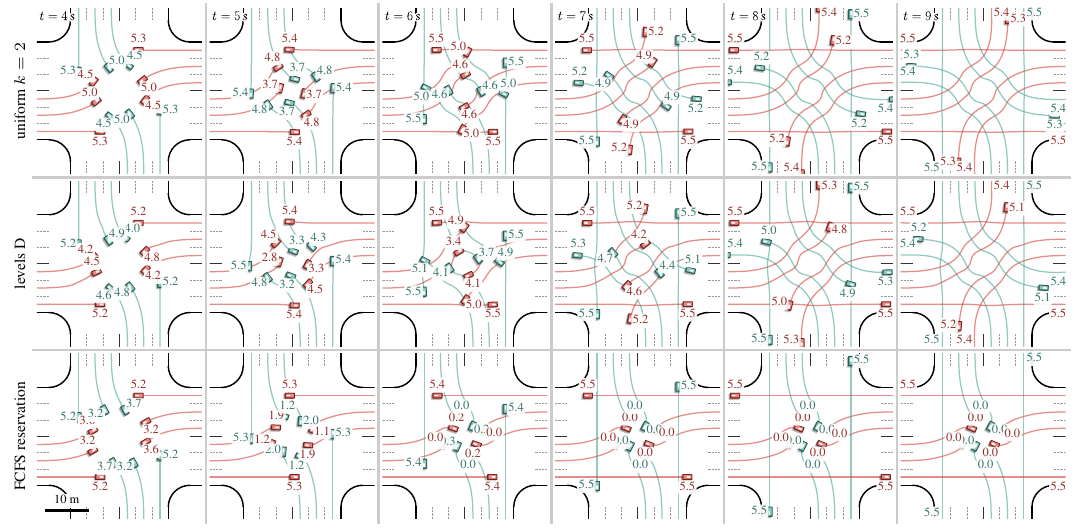}
\caption{Double-left intersection from the symmetric start at $t=4,5,\dots,9$\,s. Top: uniform $k=2$. Middle: levels D. Bottom: FCFS reservation.}
\label{fig:lls}
\end{figure*}

\emph{Symmetry need not be broken.}
Under uniform levels the eight vehicles cross without collision, messages or tie-breaking, and the closed loop remains $C_4$-invariant to numerical precision, as Proposition~\ref{prop:eq} predicts. Levels A preserve only the $180^\circ$ symmetry, while prioritized planning breaks both. All configurations realize $F$ at every conflict point. Under uniform levels, the four left-turners sweep through the center as a rotating group, with each orbit sharing one speed profile (Fig.~\ref{fig:l0}, top). Uniform $k=1$ has the lowest total and maximum delays of the level-$k$ and order-based planners (Fig.~\ref{fig:delay}); deeper reasoning realizes the same $F$ but crosses more cautiously.

\emph{Other equivariant solvers.}
Two trajectory-game solvers, iLQGames~\cite{fridovichkeil2020ilqgames} (feedback Nash) and ALGAMES~\cite{lecleach2022algames} (open-loop Nash), solve all eight problems jointly in the same closed loop with the same costs; unsupported constraints enter as penalties. Both preserve $C_4$ and realize $F$ at all 16 conflict points, with the same first passer as uniform $k=1$, consistent with Proposition~\ref{prop:eq}. On thirty near-symmetric starts, all three recover $F$ in every run. Solved to convergence by acados~\cite{verschueren2022acados}, uniform $k=1$ matches ALGAMES in mean total delay over these starts ($6.30$ against $6.28$\,s, within 0.3\%) while achieving the lowest maximum delay; iLQGames incurs 34\% more ($8.45$\,s). ALGAMES and iLQGames require 42 and 13 times the computation per step, respectively.

\emph{Breaking symmetry changes the timing, not the precedence.}
Heterogeneous levels preserve only $180^\circ$ symmetry and still realize $F$, but the level-2 vehicles yield more, producing unequal delays (Fig.~\ref{fig:delay}). An order-based coordinator must select an asymmetric ranking. We test prioritized planning, where vehicles plan sequentially, farther first, against preceding plans, and FCFS trajectory reservation, a planner-level form of reservation-based management~\cite{dresner2008multiagent} in which vehicles, in order of estimated arrival, plan against the trajectories reserved before them and reserve their own; unlike an intersection manager, it does not hold vehicles outside the box. Both baselines solve the same optimal control problem as the uniform planner and differ from it only in imposing an order of the vehicles, the factor they isolate. Neither fixes precedence: both realize $F$, since avoiding a fixed trajectory still leaves the passing order open. Instead, the ranking shifts avoidance to lower-priority vehicles, widening the gaps at conflict points and increasing delay. Near symmetry, the reservation order also switches repeatedly (Section~\ref{subsec:mc}).

\begin{figure}[t]
\centering
\includegraphics[width=\columnwidth]{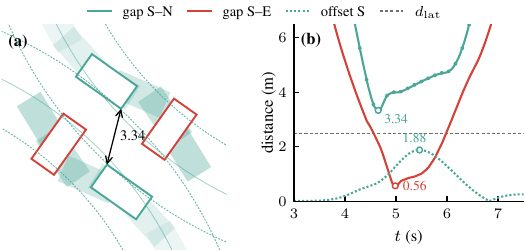}
\caption{The four middle-lane left-turners (of 12 vehicles) under uniform $k=2$ (Fig.~\ref{fig:lls}, top). (a)~At the smallest south--north gap; shaded: earlier south and north bodies every 0.5\,s; dotted: corridor edges. (b)~Body gaps and lateral offset; lines: between control updates, dots: at control updates.}
\label{fig:closeup}
\end{figure}

\begin{figure*}[t]
\centering
\includegraphics[width=\textwidth]{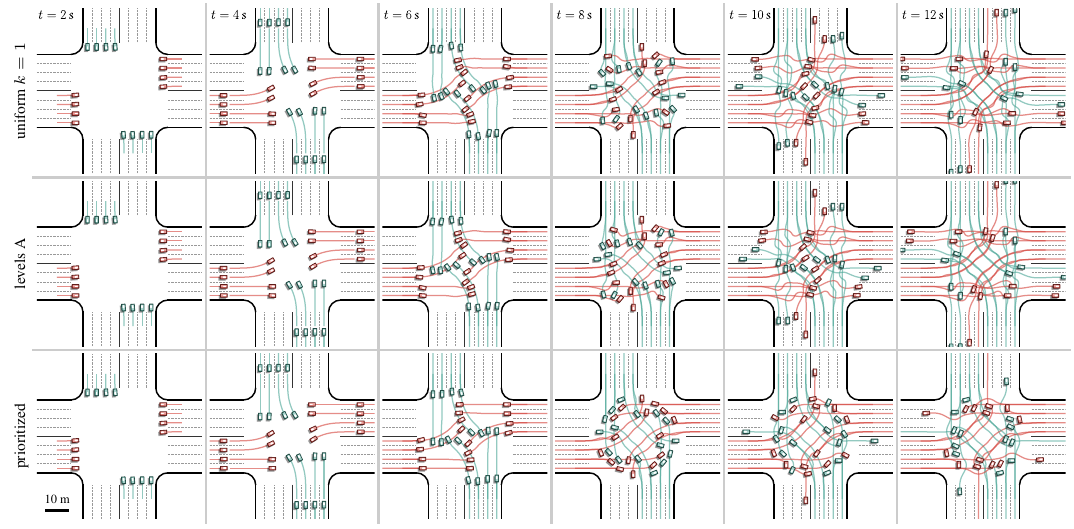}
\caption{Thirty-two vehicles from a symmetric start with four approach lanes per arm (two left, two straight) and two rows 20\,m apart, at $t=2,4,\dots,12$\,s: uniform $k=1$ (top), levels A (middle), and prioritized planning (bottom); S--N teal, E--W red, lines show paths driven, vehicles enlarged. Uniform $k=1$ preserves $C_4$ without stops; levels A preserve $180^\circ$ symmetry and clear with the same delay; prioritized planning stops 24 vehicles in the box.}
\label{fig:scale}
\end{figure*}

\emph{Two costs of an order.}
An order pays either in precedence or in timing. For an order $\pi$ with induced precedence $O_\pi$, and a coordinator $c$ realizing $\hat O_c=F$, define
\begin{equation}
\label{eq:twocosts}
\begin{aligned}
C^{\mathrm{prec}}(\pi)&=\Js(O_\pi)-\Js(F),\\
C^{\mathrm{time}}(c)&=\Js^{\mathrm{cl}}(c)-\Js^{\mathrm{cl}}(k{=}1),
\end{aligned}
\end{equation}
where $\Js^{\mathrm{cl}}$ is the closed-loop total delay. The ranking coordinators above pay the timing cost. Imposing an order at every conflict point, as in crossing-sequence methods~\cite{malikopoulos2018decentralized,ahn2018safety}, instead incurs a precedence cost. In the monotone-delay model of Fig.~\ref{fig:scenario}(a), $F$ is globally optimal and even the best of all $8!$ orders costs 83\% more. This gap persists under execution: centrally optimized trajectories with the same acceleration bound incur 81\% more delay under the best order than under $F$, and one vehicle stops. Decentralized uniform $k=1$ is faster still.

\emph{The reference sets the timing.}
Changing only level-0 isolates the role of the reference (Fig.~\ref{fig:l0}). With constant-velocity neighbors, level-0 predicts simultaneous entry and yields, while straight extrapolation misplaces turning vehicles. Level-1 then responds to neighbors predicted to yield, and the left-turners slow together. Symmetry is preserved, but the crossing is slower. Without level-0 planning the crossing stays symmetric and collision-free but is slower still, 50\% above the frozen reference. Heterogeneous levels barely change these delays. Thus the reference affects which symmetric crossing is realized more strongly than the level assignment.

\subsection{Double Left Turns}
\label{subsec:lls}
In the double-left layout each arm has three lanes, two for left turns and one straight, so 12 vehicles in three orbits meet at 36 conflict points (Figs.~\ref{fig:scenario}(b) and~\ref{fig:graph}(b)); Fig.~\ref{fig:lls} shows three planners from the symmetric start. In the precedence model $\Psym=0.63$\,s at $\Delta=1.44$\,s: the best precedence keeps only the $180^\circ$ symmetry and makes one axis's middle-lane left-turners wait 2.1\,s. The opposite middle-lane left-turners pass the center only 2.2\,m apart, so they conflict without crossing, at a point that the $180^\circ$ rotation maps to itself while swapping them. By Theorem~\ref{thm:cycle}(e) no symmetric precedence can contain this conflict, so the model, whose conflict points are crossings, leaves it out; the planners resolve it laterally (Fig.~\ref{fig:closeup}). We compare uniform $k=1$ and $k=2$, the $C_2$ assignments A and B, the assignment D, which leaves no symmetry, prioritized planning and FCFS reservation.

Although the model favors breaking the symmetry here, the fastest crossing is again symmetric. Uniform $k=2$ has the lowest delay on the double-left intersection, 13.88\,s in total (Fig.~\ref{fig:lls}, top), and both uniform levels keep the $90^\circ$ symmetry throughout, with exactly equal delays within each orbit. Uniform levels, the assignments A, B and D and prioritized planning cross without collision and realize the symmetric precedence $F$ at all 36 points. No planner realizes the asymmetric optimum of the model: uniform levels cannot, by Corollary~\ref{cor:closed}, and A, B, D and prioritized planning, which could, do not. The eight left-turners form a rotating ring in the center, and the opposite middle-lane left-turners pass its center by a symmetric lateral offset of at most 1.88\,m, within $d_{\mathrm{lat}}=2.5$\,m, at least 3.34\,m apart, also between control updates; the closest pair of the run, two adjacent-arm left-turners of the ring, is 0.56\,m apart. Levels A and B are rotations of each other, and so are their runs, to $10^{-5}$\,m, with the same total delay, 10\% above uniform $k=2$. Levels D, which leave no symmetry, form the same ring more slowly, 19\% above $k=2$ (Fig.~\ref{fig:lls}, middle). Removing the symmetry does not by itself make a planner safe from locks: with FCFS reservation all eight left-turners enter in reservation order and lock (Fig.~\ref{fig:lls}, bottom). Prioritized planning crosses, at 91\% more total delay than uniform $k=2$ and 2.8 times its maximum delay, as one middle-lane left-turner almost stops in the center. Uniform $k=1$ crosses with 51\% more delay than $k=2$, all of it on the left-turners; it was the faster level in the two-lane intersection, so the appropriate reasoning depth depends on the density of the conflict.

\begin{figure*}[t]
\centering
\includegraphics[width=\textwidth]{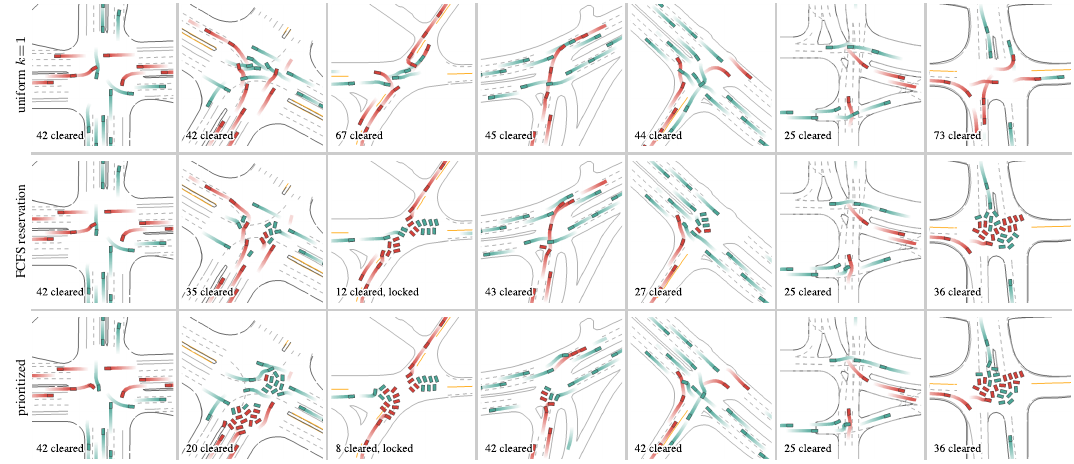}
\caption{Continuous traffic through the seven junctions of Section~\ref{subsec:stream}, from left to right as listed there. Rows: uniform $k=1$, FCFS reservation and prioritized planning, same arrival stream and instant. Colors by entry arm as in Fig.~\ref{fig:scenario}; fading: last 20 positions. Corner: vehicles cleared (Table~\ref{tab:stream}).}
\label{fig:cases}
\end{figure*}

\begin{table}[t]
\centering
\begin{threeparttable}
\caption{Summary of the symmetric starts: who passes first, and at what delay}
\label{tab:main}
\scriptsize
\setlength{\tabcolsep}{1.6pt}
\begin{tabularx}{\columnwidth}{ll>{\centering\arraybackslash}X>{\centering\arraybackslash}X>{\centering\arraybackslash}Xc>{\centering\arraybackslash}X>{\centering\arraybackslash}X}
\toprule
Start & Planner & Sym. & $=F$ & Coll. & $\Js$ / $J_{\max}$ & Fair. & $T_{\mathrm{all}}$\\
\midrule
\multirow{6}{*}{\shortstack[l]{8}} & \cellcolor{lightcyan}\textbf{uniform $k=1$} & \cellcolor{lightcyan}$C_4$ & \cellcolor{lightcyan}\textbf{16/16} & \cellcolor{lightcyan}0 & \cellcolor{lightcyan}6.15 / \textbf{0.83} & \cellcolor{lightcyan}\textbf{0.00} & \cellcolor{lightcyan}9.38\\
 & ALGAMES & $C_4$ & \textbf{16/16} & 0 & \textbf{6.10} / 0.86 & \textbf{0.00} & \textbf{9.25}\\
 & iLQGames & $C_4$ & \textbf{16/16} & 0 & 8.40 / 1.12 & \textbf{0.00} & 9.52\\
 & levels A & $C_2$ & \textbf{16/16} & 0 & 6.64 / 0.99 & 0.11 & 9.38\\
 & prioritized & -- & \textbf{16/16} & 0 & 8.90 / 1.29 & 0.13 & 9.65\\
 & FCFS & -- & \textbf{16/16} & 0 & 9.04 / 1.38 & 0.14 & 9.78\\
\midrule
\multirow{5}{*}{\shortstack[l]{12,\\double\\left}} & \cellcolor{lightcyan}\textbf{uniform $k=1$} & \cellcolor{lightcyan}$C_4$ & \cellcolor{lightcyan}\textbf{36/36} & \cellcolor{lightcyan}0 & \cellcolor{lightcyan}21.01 / 2.96 & \cellcolor{lightcyan}\textbf{0.00} & \cellcolor{lightcyan}13.40\\
 & \cellcolor{lightcyan}\textbf{uniform $k=2$} & \cellcolor{lightcyan}$C_4$ & \cellcolor{lightcyan}\textbf{36/36} & \cellcolor{lightcyan}0 & \cellcolor{lightcyan}\textbf{13.88 / 1.54} & \cellcolor{lightcyan}\textbf{0.00} & \cellcolor{lightcyan}\textbf{11.93}\\
 & levels A & $C_2$ & \textbf{36/36} & 0 & 15.23 / 1.94 & 0.24 & 12.20\\
 & prioritized & -- & \textbf{36/36} & 0 & 26.54 / 4.35 & 0.43 & 14.88\\
 & FCFS & -- & -- & 0 & lock & -- & --\\
\midrule
\multirow{4}{*}{\shortstack[l]{16,\\rows\\10\,m}} & \cellcolor{lightcyan}\textbf{uniform $k=1$} & \cellcolor{lightcyan}$C_4$ & \cellcolor{lightcyan}44/48 & \cellcolor{lightcyan}0 & \cellcolor{lightcyan}\textbf{19.59 / 1.74} & \cellcolor{lightcyan}\textbf{0.00} & \cellcolor{lightcyan}\textbf{12.06}\\
 & levels A & $C_2$ & -- & 0 & lock 4/16 & -- & --\\
 & prioritized & -- & -- & 0 & lock 14/16 & -- & --\\
 & FCFS & -- & \textbf{48/48} & 0 & 90.60 / 16.79 & 4.58 & 27.21\\
\midrule
\multirow{4}{*}{\shortstack[l]{32,\\4 lanes}} & \cellcolor{lightcyan}\textbf{uniform $k=1$} & \cellcolor{lightcyan}$C_4$ & \cellcolor{lightcyan}188/192 & \cellcolor{lightcyan}0 & \cellcolor{lightcyan}45.51 / 2.34 & \cellcolor{lightcyan}\textbf{0.00} & \cellcolor{lightcyan}17.29\\
 & levels A & $C_2$ & \textbf{192/192} & 0 & \textbf{45.09 / 2.31} & 0.65 & \textbf{16.89}\\
 & prioritized & -- & -- & 0 & lock 8/32 & -- & --\\
 & FCFS & -- & -- & 0 & lock 16/32 & -- & --\\
\bottomrule
\end{tabularx}
\begin{tablenotes}
\footnotesize
\item Times in s. Sym.: the symmetry group the run keeps (--: none). $=F$: conflict points passed in the order of $F$. Coll.: steps with overlapping vehicles. Fairness: largest spread of delays among vehicles in symmetric positions. $T_{\mathrm{all}}$: time until the last vehicle has crossed. lock $m/N$: vehicles stand still in the box after $m$ of $N$ have left. ALGAMES and iLQGames solve all eight problems jointly and need 42 and 13 times the computation per step of uniform $k=1$. Bold: best in the block.
\end{tablenotes}
\end{threeparttable}
\end{table}

\subsection{Up to 32 Vehicles}
\label{subsec:scale}
Crowding separates the planners (Fig.~\ref{fig:scale} and Table~\ref{tab:main}): the uniform planner keeps the symmetry and keeps moving, while prioritized planning locks in both crowded starts. We extend the eight-vehicle scene by further rows: every lane holds $n_{\mathrm r}$ vehicles at a gap $h$, so $N=8n_{\mathrm r}$ with two lanes per arm, and the start stays $C_4$-symmetric with $N/4$ orbits. A follower shares the conflict points of the vehicle ahead of it, and $F$ is evaluated on the pairs of different lanes. Fig.~\ref{fig:scale} shows the 32-vehicle start with four lanes per arm, where levels A clear at the same delay as uniform $k=1$ and prioritized planning stops 24 vehicles in the box, and Table~\ref{tab:main} summarizes all symmetric starts, from 8 to 32 vehicles, one run each. At $h=10$\,m uniform $k=1$ clears all 16 vehicles, prioritized planning leaves two vehicles standing in the box, and levels A, which keep the $180^\circ$ symmetry, lock after four vehicles have left. With 20\,m between rows uniform $k=1$ clears all 24 and all 32 vehicles, keeps $C_4$, collides with no one and delays no vehicle by more than 1.02\,s. With four approach lanes per arm and two rows of 16, all 32 vehicles are in the box at once at $t=5.8$\,s, and they cross without stopping (the lowest speed is 2.5\,m/s) and keep $C_4$. The realized precedence equals $F$ at all but one orbit of four conflict points; with 16 vehicles these are near-ties, where a straight-lane leader passes 0.3\,s before the follower of the next arm that $F$ puts first by 1\,m of arc. The solve time per vehicle grows from 8\,ms at 8 vehicles to 17\,ms at 32, below the step of 0.134\,s, because here every vehicle plays against all others to keep the start exactly symmetric. In continuous traffic each vehicle plays only against its seven nearest vehicles, and the time per vehicle and step stays at 4.0\,ms (Section~\ref{subsec:stream}).

\section{Beyond the Symmetric Start}
\label{sec:analysis}
At the symmetric start an order must break ties. The results persist away from it: we let the vehicles arrive as a continuous stream through real junctions, move the start points, add noise, and replace our simulator by CARLA.

\begin{table}[t]
\centering
\begin{threeparttable}
\caption{Vehicles cleared in continuous traffic through the junctions}
\label{tab:stream}
\scriptsize
\setlength{\tabcolsep}{0.6pt}
\begin{tabularx}{\columnwidth}{l>{\columncolor{lightcyan}\centering\arraybackslash}X>{\centering\arraybackslash}X>{\centering\arraybackslash}X>{\columncolor{lightcyan}\centering\arraybackslash}X>{\centering\arraybackslash}X>{\centering\arraybackslash}X>{\centering\arraybackslash}X>{\centering\arraybackslash}X>{\centering\arraybackslash}X}
\toprule
 & \multicolumn{3}{c}{Same problem, 60 or 120\,s} & \multicolumn{6}{c}{SUMO junction rules, 180\,s}\\
\cmidrule(lr){2-4}\cmidrule(lr){5-10}
Junction & $k{=}1$ & FCFS & Prio. & $k{=}1$ & Stop & Act. & Fixed & Major & Right\\
\midrule
four-arm  & \textbf{42} & \textbf{42} & \textbf{42} & \textbf{114} & 86 & 76\textcolor{red}{(4)} & 74\textcolor{red}{(1)} & 25\textcolor{red}{L} & 38\\
skewed    & \textbf{42} & 35 & 20 & \textbf{124} & 92\textcolor{red}{(19)} & 83\textcolor{red}{(24)} & 78\textcolor{red}{(15)} & 51 & 61\\
side road & \textbf{67} & 12\,\textcolor{red}{L} & 8\,\textcolor{red}{L} & \textbf{111} & 58\textcolor{red}{(7)} & 47\textcolor{red}{(7)}\textcolor{red}{L} & 51\textcolor{red}{(6)} & 29\textcolor{red}{(1)}\textcolor{red}{L} & 36\textcolor{red}{(1)}\\
acute     & \textbf{45} & 43 & 42 & \textbf{120} & 93 & 91 & 95 & 35 & 71\\
three-arm & \textbf{44} & 27 & 42 & \textbf{119} & 91 & 67 & 81 & 68 & 75\\
C1 & \textbf{25} & \textbf{25} & \textbf{25} & \textbf{120} & 107 & 89 & 81 & 44\textcolor{red}{L} & 59\\
C2 & \textbf{73} & 36 & 36 & \textbf{121} & 73\textcolor{red}{(7)} & 68\textcolor{red}{(4)} & 63\textcolor{red}{(4)} & 37\textcolor{red}{(3)} & 48\\
\bottomrule
\end{tabularx}
\begin{tablenotes}
\footnotesize
\item Left: uniform $k=1$, FCFS reservation and prioritized planning share the same optimal control problem and arrival stream, over 60\,s (side road and C2: 120\,s). Right: SUMO rules (all-way stop, actuated and fixed-time signals, priority road, right-before-left) with SUMO's vehicle model, the same routes, with arrivals at 0.8\,veh/s on every junction; three-seed means. Red: L denotes a lock (no vehicle exits for 30\,s); parentheses count colliding vehicle pairs, summed over seeds. Uniform $k=1$ collides or locks in none of the runs.
\end{tablenotes}
\end{threeparttable}
\end{table}

\begin{figure*}[t]
\centering
\includegraphics[width=\textwidth]{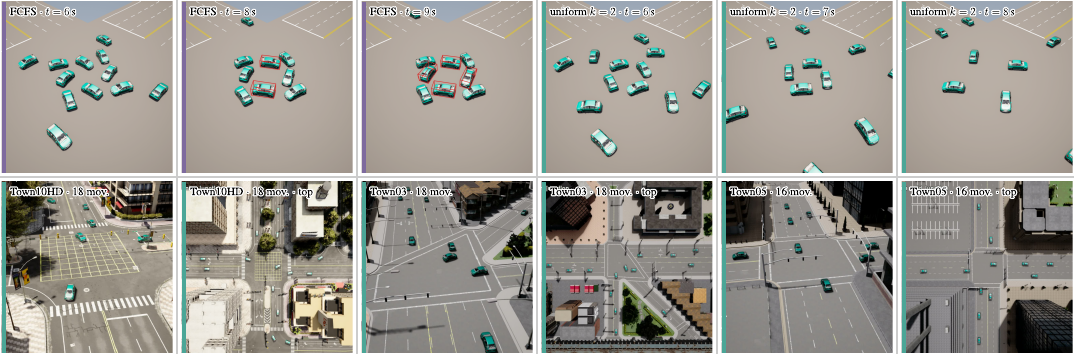}
\caption{Closed loop in CARLA; left bar: purple FCFS reservation, teal uniform levels. Top: the double-left intersection from the symmetric start; FCFS reservation locks the eight left-turners in the center (red boxes, $t=6$, $8$, $9$\,s), uniform $k=2$ passes them as a rotating ring ($t=6$, $7$, $8$\,s). Bottom: continuous traffic, uniform $k=1$, at Town10HD, Town03 and Town05, $t\approx45$\,s.}
\label{fig:cosim}
\end{figure*}

\subsection{Continuous Traffic}
\label{subsec:stream}
So far one wave of vehicles crosses an empty intersection. In continuous traffic every arrival meets the vehicles already on the approaches, and the state is never symmetric. The planner runs in continuous traffic as well (Fig.~\ref{fig:cases} and Table~\ref{tab:stream}). We take seven junctions of different topology: from the Waymo Open Motion~\cite{ettinger2021waymo} and nuScenes~\cite{caesar2020nuscenes} maps distributed with MetaDrive~\cite{li2023metadrive}, a four-arm junction with 23 movements, a skewed four-arm junction with 21, a side road meeting a curved arterial with 8, an acute four-arm junction with 10, and a three-arm junction with 10; from the lane topology of the nuPlan~\cite{caesar2021nuplan} and INTERACTION~\cite{zhan2019interaction} maps, two T-junctions 27--29\,m apart with 8 (C1) and a three-lane merge before the junction with 7 (C2). Each movement follows the recorded lane centerlines from 45\,m before the junction to 20\,m after it, vehicles enter every movement as a Poisson process at a total rate set by the geometry of the junction, $1.2$ vehicles per second at the four junctions with wide approaches and $0.8$ at the side road, C1 and C2, where streams share a narrow entry or merge before the box, and every vehicle runs the optimal control problem of Section~\ref{subsec:ocp} with uniform $k=1$ against its seven nearest vehicles within $45$\,m, so that each problem has the size of the eight-vehicle game. On average 15--24 vehicles are on the map, up to 27, and none collides or locks; the smallest gap between two vehicle bodies is $0.38$\,m and the mean delay over the route, against driving it at $v_{\max}$, $2.4$--$3.7$\,s.

On the intersection of Fig.~\ref{fig:scenario}(a), at $1.0$ vehicles per second, that is $900$ per hour and arm, uniform $k=1$ clears 58 vehicles in $70$\,s and FCFS reservation 45, in one run; uniform $k=1$ clears 29\% more, with 12\% less mean delay and 10 vehicles left on the approaches against 23. The precedence the planner realizes in continuous traffic is $F$ without any symmetry: at a conflict point crossed by two vehicles, the one with the earlier free-flow arrival from its entry passes first in 97.7--99.8\% of the 58--460 crossings of each run, on all eight junctions.

On the seven junctions, FCFS reservation and prioritized planning run with the same optimal control problem on the same arrival streams (Table~\ref{tab:stream}, left). A precedence decided at each conflict point lets vehicles pass that an order of the vehicles holds back. Both ranking planners lock at the side road: after 12 and 8 vehicles have crossed, no vehicle leaves for $30$\,s while 46 and 44 wait, whereas uniform $k=1$ clears 67 vehicles of the same stream. Uniform $k=1$ also clears more at the skewed and three-arm junctions, and at the merge C2 both ranking planners end with 40 vehicles stopped before it. At C1 all three clear the same 25 vehicles, uniform $k=1$ at the lowest mean delay. No run collides. Fig.~\ref{fig:cases} shows where the planners differ. Where the movements barely interact, the three rows are almost identical, and an order costs little. Where they do, a ranking queues the vehicles: the ranking planners gather them in the center of the skewed and three-arm junctions and before the merge C2, and at the side road both stop with the vehicles of both approaches packed at the merge, while uniform $k=1$ keeps both streams moving through the same merge.

\emph{Against road rules.} The junctions are taken from real maps, so we also compare with the rules that govern such junctions in practice. SUMO~\cite{lopez2018sumo} applies its own junction logic to the same routes and arrival process: all-way stop, actuated and fixed-time signals, priority road and right-before-left. Over the first $180$\,s (Table~\ref{tab:stream}, right), uniform $k=1$ clears more vehicles than every rule on every junction, 12--92\% more than the best rule, with no collision and no lock. The rules collide on the four-arm, skewed, side-road and merge junctions, whose geometry their phases and yield relations do not fit, the priority road locks the four-arm junction and C1, and two rules lock the side road once each. A run clears 103--136 vehicles in the 180\,s, 2,485 in the 21 runs. Up to 56 vehicles are on a junction at once, and the mean solve time per vehicle and step stays between 3 and 5\,ms whether 2 or 56 vehicles are present: the cost is set by the seven neighbors, not by the traffic.

\subsection{Closed Loop in CARLA}
\label{subsec:cosim}
We run the planners in closed loop with CARLA: CARLA integrates the vehicle dynamics, and the planners, unchanged, replan at every step from the states measured in CARLA (Fig.~\ref{fig:cosim}; videos in the multimedia attachment). A low-level controller tracks the planned path and speed: over all runs, the CARLA vehicles stay within $7$\,cm of the planned path, within $2.0$\,cm in 95\% of the steps, and their speed differs from the planned one by $0.05$--$0.08$\,m/s on average. The runs of the uniform planners finish without collision and pass every conflict point in the order of $F$, as in our simulation, and every run is slower than in our simulation. With eight vehicles, uniform $k=1$ and levels A keep the lowest total delays in CARLA, 10.30 and 10.22\,s, against 12.64\,s for prioritized planning and 12.68\,s for FCFS reservation, which cost $23\%$ more than uniform $k=1$. On the double-left intersection FCFS reservation locks in the center as in our simulation: eight left-turners stop there, only four vehicles leave, and the CARLA vehicles touch, whereas uniform $k=2$ clears all twelve (Fig.~\ref{fig:cosim}). Prioritized planning also clears all twelve, with 14\% more total delay than uniform $k=2$ (28.63 against 25.05\,s).

\begin{figure}[!tb]
\centering
\includegraphics[width=\columnwidth]{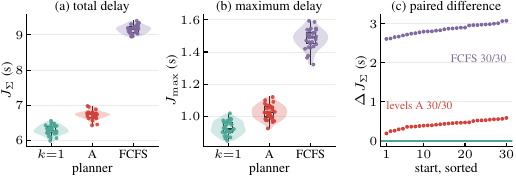}
\caption{Thirty near-symmetric starts (eight vehicles). (a)~Total delay and (b)~maximum delay of uniform $k=1$, levels A and FCFS reservation: violin, box (whiskers: minimum to maximum) and one dot per start. (c)~Paired difference of the total delay to uniform $k=1$ from the same start, sorted; points above zero are starts at which uniform $k=1$ is better.}
\label{fig:mc}
\end{figure}

We also run the planner of Section~\ref{subsec:stream} in continuous traffic through three junctions of the CARLA towns, with the scenery and vehicle dynamics of CARLA (Fig.~\ref{fig:cosim}, bottom): Poisson arrivals at $0.8$ vehicles per second for $90$\,s, every vehicle controlled by uniform $k=1$ against its seven nearest vehicles, and the routes and reference lines taken from the CARLA map. On the busiest junction of Town10HD, with 18 movements and 51 crossing conflicts, and on Town03 and Town05, 58, 57 and 48 vehicles leave, with up to 24 on the junction at once, no contact between vehicles and no lock; the vehicles stay within 2\,cm of their paths in 95\% of the steps.

Under CARLA's dynamics no planner keeps the exact symmetry: the $90^\circ$ symmetry error \eqref{eq:symerr} of every run exceeds $10^{-2}$ (in m, m/s and rad) within $1.8$\,s. The uniform planner still keeps the delays closest to equal within each orbit, a spread of $0.05$\,s against $0.16$, $0.12$ and $0.19$\,s for levels A, prioritized planning and FCFS reservation, and the lowest maximum delay, $1.56$\,s against $1.57$, $1.77$ and $1.83$\,s.

\subsection{Near-Symmetric Starts and Process Noise}
\label{subsec:mc}
We draw 30 random starts in which every vehicle's start distance is perturbed by $U[-0.5,0.5]$\,m and its initial speed by $U[-0.5,0.5]$\,km/h, and run uniform $k=1$, levels A and FCFS reservation from the same 30 starts. To test Theorem~\ref{thm:near}(c), all starts lie in its region: in the precedence model, $F$ is the same for every start and is the unique optimum. Fig.~\ref{fig:mc} shows the results.

Uniform $k=1$ keeps its advantage away from exact symmetry. Its mean total delay is $6.30$\,s, against $6.73$\,s for levels A and $9.15$\,s for FCFS reservation; it is lower than both at all 30 starts, by 7\% and 45\% on average (sign test $p=1.9\times10^{-9}$). All 90 runs are collision-free, and the realized precedence equals $F$ at all 16 points in every run. In 16 of the 30 runs FCFS reservation swaps two vehicles of the same orbit during the approach, consistent with Theorem~\ref{thm:near}(a). These switches do not reach the conflict points; their cost is again in the timing.

The same holds under persistent disturbances. From the symmetric start we add independent Gaussian noise to the executed state of every vehicle at every step (standard deviations $5$\,cm, $0.05$\,m/s and $0.01$\,rad), with 10 realizations shared by the three planners and observed alike by all vehicles (Table~\ref{tab:noise}). Uniform $k=1$ realizes $F$ at all 16 points in every run, never slows below its initial speed, and has the lowest total delay in all 10 realizations, 4\% above the undisturbed run (sign test $p=0.002$ against both). The reservation order, counting every change of the order of any two vehicles, changes 12 times per run on average, against 4.4 times from the perturbed starts. All 30 runs are collision-free. With independent observation noise of the same size, so that each vehicle computes all level-0 plans from its own view, uniform $k=1$ still realizes $F$ at all 16 points without collision, also with noise four times larger.

\begin{table}[t]
\centering
\begin{threeparttable}
\caption{Noise, mean over realizations}
\label{tab:noise}
\footnotesize
\setlength{\tabcolsep}{1.0pt}
\begin{tabularx}{\columnwidth}{l>{\centering\arraybackslash}X>{\centering\arraybackslash}Xc>{\centering\arraybackslash}X>{\centering\arraybackslash}X}
\toprule
Planner & \mbox{Prec. $=F$} & Coll. &
\mbox{$\Js$ / $J_{\max}$ (s)} &
\mbox{Fair. (s)} & \mbox{$d_{\min}$ (m)}\\
\midrule
\multicolumn{6}{l}{\emph{process noise}}\\
\rowcolor{lightcyan}
\textbf{uniform $k=1$} & \textbf{10/10} & \textbf{0} & \textbf{6.42 / 0.93} & \textbf{0.17} & \textbf{3.07}\\
levels A & \textbf{10/10} & \textbf{0} & 6.85 / 1.10 & 0.29 & 2.92\\
FCFS reserv. & \textbf{10/10} & \textbf{0} & 9.17 / 1.41 & 0.25 & 2.82\\
\midrule
\multicolumn{6}{l}{\emph{observation noise, uniform $k=1$}}\\
same level & 10/10 & 0 & 6.23 / 0.86 & 0.05 & 3.35\\
four times larger & 5/5 & 0 & 6.28 / 0.86 & 0.04 & 3.22\\
\bottomrule
\end{tabularx}
\begin{tablenotes}
\footnotesize
\item Prec.\ $=F$: realizations with $F$ at all 16 points. Coll.: sum; $d_{\min}$: minimum.
\end{tablenotes}
\end{threeparttable}
\end{table}

\section{Discussion}
\label{sec:disc}

\emph{When symmetry must be broken.} By Theorem~\ref{thm:cycle}(e), the precedence model admits a symmetric solution unless some symmetry fixes a conflict point and swaps its two vehicles; then a symmetric solution must avoid the conflict in space. Two robots exchanging positions through a common point~\cite{grover2020symmetry,grover2023before} have no room to do so; the opposite middle-lane left-turners of the double-left intersection do, and the symmetric planners resolve their conflict by a symmetric lateral offset. Unlike the stable symmetric deadlocks of~\cite{grover2020symmetry}, the uniform planners never locked, consistent with the model: $F$ has no coherent cycle (Lemma~\ref{lem:F}), so no vehicle waits for one that waits for it. Regime~II is the other candidate. There the model predicts a 9\% gain from breaking, which no planner realized: the model fixes the paths and resolves conflicts only in time, whereas the planners also resolve them laterally, an option the model cannot express. The same center conflict locked FCFS reservation.

\emph{The role of the reference.} Equivariance keeps the symmetry but does not choose among the symmetric precedences. Both references realized $F$, the frozen one at lower delay, and without level-0 planning the crossing was 50\% slower (Section~\ref{subsec:abl}). A solver that iterates to an equilibrium, such as ALGAMES or iLQGames, also starts from an initialization, and that initialization plays the role of a level-0.

\emph{The order of passage outlives exact symmetry.} Under CARLA's vehicle dynamics every run loses exact rotational symmetry within $1.8$\,s (Section~\ref{subsec:cosim}), yet the uniform planners keep the predicted order of passage at every conflict point, as they do from perturbed starts and under noise (Section~\ref{subsec:mc}). This is what Theorem~\ref{thm:near}(c) predicts: $F$ is constant on a neighborhood of the symmetric state, so the passing order survives the loss of the symmetry that selected it, and the results do not depend on a start that is symmetric to numerical precision.

\emph{Limitations.} The planner was designed with a kinematic model and identical vehicles. We test it under process and observation noise and with CARLA's vehicle dynamics (Sections~\ref{subsec:mc} and~\ref{subsec:cosim}). Its level-0 is a common reference for vehicles that approach from outside the conflict zone (Proposition~\ref{prop:level0}(b)), and it assumes that all vehicles run the same problem and solver (Assumption~\ref{ass:inv}) and replan synchronously; Table~\ref{tab:noise} relaxes the common observation. Collision avoidance is a cost, so safety is verified on the executed trajectories, not guaranteed; an identity-free safety filter would keep the symmetry results.

\section{Conclusion}
\label{sec:concl}
Symmetric conflicts are commonly resolved by breaking the symmetry. We showed that this need comes from representing coordination as an order of agents, which can never be symmetric and, under any equivariant order rule, switches near symmetry. When agents of one symmetry orbit conflict, every symmetric conflict-point precedence is cyclic; the per-point first-come-first-served precedence stays the same cycle near symmetry and is optimal in the standard intersection. A uniform level-$k$ planner keeps the symmetry by equivariance, and its level-0 reference predicts this cycle; from a symmetric start, eight vehicles cross without collision, communication or tie-breaking and realize it, and up to thirty-two keep the symmetry. An order pays either at the conflict points or in the timing; from the symmetric start heterogeneous levels change how vehicles drive but not who passes first, and in a denser intersection where the model predicts that breaking pays, a uniform planner was faster than the best symmetry-breaking one. In continuous traffic, where the state is never symmetric, the planner still realizes the per-point precedence in 97.7\% or more of the crossings on all eight junctions. Whether symmetry must be broken is thus decided by the representation of coordination: identical agents with equivariant policies need no tie-breaking whenever the coordination variable admits symmetric values and the best of them is optimal. The structural results use only the symmetry group of the instance and the absence of identities in the policy, so they apply in principle to other junctions with rotational symmetry and other deterministic planners, including learned ones with shared parameters. Partially symmetric traffic, further layouts, heterogeneous dynamics and an experimental platform are natural next steps.

\appendix[Proofs]
\label{app:proofs}

\subsection{Proofs of the Main Results}

\begin{IEEEproof}[Proof of Lemma~\ref{lem:F}]
The idea is that along a coherent cycle of $F$ the free-flow arrival of the second agent can only grow, so the cycle cannot close. A precedence is feasible if and only if it has no coherent cycle (Section~\ref{subsec:precedence}, Appendix~\ref{app:paths}). For a precedence $O$, let $\nu(e)$ be the free-flow arrival at $e$ of the agent that passes $e$ second. Take an arc $e\to e'$ of a coherent cycle of $F$; let $u$ be second at $e$ and first at $e'$, and let $v$ be second at $e'$. The path order of $u$ and the definition \eqref{eq:F} of $F$ give
\begin{equation}
\nu(e)=\tau_u(e)<\tau_u(e')\leq\tau_v(e')=\nu(e').
\end{equation}
Thus $\nu$ increases strictly along every arc, and no coherent cycle of $F$ exists.
\end{IEEEproof}

\begin{IEEEproof}[Proof of Theorem~\ref{thm:cycle}]
\emph{(a)} By Definition~\ref{def:sym}(c) and the absence of ties,
\begin{equation}
F(\gamma e)=\argmin_{u\in\gamma e}\tau_u(\gamma e)=\gamma\argmin_{u\in e}\tau_u(e)=\gamma F(e),
\end{equation}
so $F\in\Inv$; it is feasible by Lemma~\ref{lem:F}.

\emph{(b)} Let $E(W)$ be the conflicts inside the orbit $W$, and for $i\in W$ let $a(i)$ and $b(i)$ be the numbers of them at which $i$ passes first and second. Since $O(\gamma e)=\gamma O(e)$ and $\gamma$ permutes $E(W)$, $a$ and $b$ are constant on $W$, and counting the conflicts of $E(W)$ by their first and by their second agent gives
\begin{equation}
|W|\,a=|E(W)|=|W|\,b,\qquad\text{hence } a=b.
\end{equation}

\emph{(c)} By (b), $b>0$ when $E(W)\neq\emptyset$, so every agent of $W$ has positive in-degree in the precedence restricted to $W$. A finite digraph in which every vertex has positive in-degree contains a directed cycle. Order-induced precedences are acyclic and therefore not in $\Inv$. If an order $<$ of $\mathcal V$ were invariant and $\gamma i\neq i$, the finite orbit of $i$ under $\langle\gamma\rangle$ would have no $<$-least element: if $m$ were least, then $m<\gamma m<\gamma^2m<\cdots<\gamma^n m=m$ for the order $n$ of $\gamma$, a contradiction.

\emph{(d)} \eqref{eq:eqdelay} with $\gamma\cdot O=O$.

\emph{(e)} If $\gamma e=e$ and $\gamma i=j$ for $e=\{i,j\}$, an invariant $O$ satisfies $O(e)=O(\gamma e)=\gamma O(e)\neq O(e)$, so $\Inv=\emptyset$. Conversely, call $O$ \emph{weakly first-come-first-served} if $\tau_{O(e)}(e)\leq\tau_j(e)$ for every $e=\{O(e),j\}$. The proof of Lemma~\ref{lem:F} uses only this inequality and the strict increase of $\tau$ along each path, so every such $O$ is feasible. Choose a representative $e$ of each orbit of conflict points, let $O(e)$ be an agent of $e$ with the earlier free-flow arrival, and set $O(\gamma e)=\gamma O(e)$. This is well defined, because every $\gamma$ that fixes $e$ fixes both of its agents; $O$ is invariant, and weakly first-come-first-served by Definition~\ref{def:sym}(c).
\end{IEEEproof}

\begin{IEEEproof}[Proof of Theorem~\ref{thm:near}]
\emph{(a)} Let $U$ be a neighborhood of $S^\star$; shrinking it, let $U$ be a ball around $S^\star$. It is $\Gamma$-invariant, because $\Gamma$ acts isometrically and fixes $S^\star$. The set $\bigcap_{\gamma\in\Gamma}\gamma\cdot\mathcal G$ is open and dense, so it contains some $S\in U$, and then, for every $\gamma\in\Gamma$,
\begin{equation}
\gamma\cdot S\in U\cap\mathcal G,\qquad \pi(\gamma\cdot S)=\gamma\cdot\pi(S).
\end{equation}
If $\gamma\cdot\pi(S)=\gamma'\cdot\pi(S)$, the permutation $\gamma^{-1}\gamma'$ preserves a total order of the finite set $\mathcal V$, so it is the identity, and $\gamma=\gamma'$ because the action is faithful. The $|\Gamma|$ orders $\pi(\gamma\cdot S)$ are therefore pairwise distinct. In words, the rotated copies of a nearby state are equally near, and the rule must rank each copy differently. A continuous extension of $\pi$ to $S^\star$ would be constant near $S^\star$, which this excludes.

\emph{(b)} Let $O$ be the precedence induced by $\pi(S)$; it is acyclic. If $\gamma\cdot O$ and $O$ agreed on the conflicts inside $W$ for every $\gamma$, the restriction of $O$ to $W$ would be $\Gamma$-invariant and hence cyclic by Theorem~\ref{thm:cycle}(c), a contradiction. So some $\gamma\cdot O$, the precedence induced by $\pi(\gamma\cdot S)$, differs from $O$ at a conflict inside $W$.

\emph{(c)} Write $D_e=\tau_i(e)-\tau_j(e)$ for $e=\{i,j\}$. If $\|\tau(S)-\tau(S^\star)\|_\infty<\underline w/2$, then for every $e$
\begin{equation}
|D_e(S)-D_e(S^\star)|<\underline w\leq|D_e(S^\star)|,
\end{equation}
so $D_e$ has the same sign at $S$ and $S^\star$, and $F(S)=F(S^\star)$ by \eqref{eq:F}. For a fixed precedence, feasibility does not depend on $\tau$, and the least delays are continuous in $\tau$ by \eqref{eq:longest}. With finitely many precedences, a strict optimality gap at $S^\star$ persists on a neighborhood.

\emph{(d)} Let $\rho(p)=\Pr[\pi(S_t)=p]$. Since $\gamma\cdot S_t$ has the law of $S_t$ and $\pi$ is equivariant,
\begin{equation}
\begin{aligned}
\rho(\gamma\cdot p)&=\Pr[\pi(\gamma\cdot S_t)=\gamma\cdot p]\\
&=\Pr[\gamma\cdot\pi(S_t)=\gamma\cdot p]=\rho(p).
\end{aligned}
\end{equation}
By the proof of (a), the $|\Gamma|$ orders $\gamma\cdot p$ are distinct, so $|\Gamma|\rho(p)\leq1$. By independence,
\begin{equation}
\Pr[\pi(S_{t+1})=\pi(S_t)]=\sum_p\rho(p)^2\leq\max_p\rho(p)\leq\frac1{|\Gamma|}.
\end{equation}
Equality holds for a rule whose image is a single orbit of orders, for example the cyclic order that starts at the agent of an orbit with the earliest estimated arrival. For the induced precedences, $O_{\gamma\cdot p}=\gamma\cdot O_p$, so their law is $\Gamma$-invariant as well. Each $O_p$ is acyclic, hence not in $\Inv$ by Theorem~\ref{thm:cycle}(c), so its orbit $\{\gamma\cdot O_p\}$ has at least two elements of equal probability, and the same computation bounds the probability that the induced precedence repeats by $1/2$. For four left-turners on arms $0,\dots,3$, the order $0<2<1<3$ and its $180^\circ$ rotation $2<0<3<1$ induce the same precedence; the rule that starts this pattern at the left-turner with the earliest estimated arrival therefore induces two precedences with probability $1/2$ each, and equality holds. The statement on $F$ is (c).
\end{IEEEproof}

\begin{IEEEproof}[Proof of Proposition~\ref{prop:eq}]
\emph{(a)} Let $\gamma\in\Gamma'$ and suppose $\gamma\cdot S(t)=S(t)$. By \eqref{eq:idfree}, $u_{\gamma i}(t)=\mu_{\gamma i}(\gamma\cdot S(t))=\mu_i(S(t))=u_i(t)$, so agents $i$ and $\gamma i$ apply the same inputs from rigidly transported states. The model \eqref{eq:kin} commutes with $g_\gamma$ (Appendix~\ref{app:terms}), so $\gamma\cdot S(t^+)=S(t^+)$. Conflict points are transported with the paths, so passage times, realized precedence and delays are invariant.

\emph{(b)} The idea is that at every level a rotated agent faces the rotated copy of the same problem, so it returns the rotated plan. Let $\gamma\in\Gamma_{\mathbf k}$. We show by induction on the level $\ell$ that the plans are transported,
\begin{equation}
\label{eq:transport}
\xi^{(\ell)}_{\gamma i}(\gamma\cdot S)=g_\gamma\cdot\xi^{(\ell)}_i(S)\qquad\text{for all } i\in\mathcal V.
\end{equation}
\emph{Level 0.} The frozen neighbors of $\gamma i$ in the state $\gamma\cdot S$ are the transported neighbors of $i$ in $S$, so \eqref{eq:inv} gives \eqref{eq:transport}.

\emph{Level $\ell\geq1$.} By the induction hypothesis, the predictions used by $\gamma i$ form the multiset
\begin{equation}
\{\xi^{(\ell-1)}_j(\gamma\cdot S)\}_{j\neq\gamma i}=\{g_\gamma\cdot\xi^{(\ell-1)}_m(S)\}_{m\neq i},
\end{equation}
and \eqref{eq:inv} gives \eqref{eq:transport} again. The agents not computed at level $\ell$, those with $k_j<\ell$, form a $\Gamma_{\mathbf k}$-invariant set, so their fallback predictions are transported as well.

\emph{Closed loop.} Agent $\gamma i$ executes level $k_{\gamma i}=k_i$, and executing the first portion of a trajectory commutes with $g_\gamma$; this is \eqref{eq:equiv}.
\end{IEEEproof}

\begin{IEEEproof}[Proof of Proposition~\ref{prop:level0}]
\emph{(a)} Fix the plans $t_j$ of the other agents and let $e=\{i,j\}\in E_i$. Given the passage time of $i$ at $e^-$, the admissible passage times at $e$ are
\begin{equation}
[L,\infty)\setminus\big(t_j(e)-\Delta,\ t_j(e)+\Delta\big),\qquad L=\tau_i(e)+\delta_i(e^-),
\end{equation}
whose least element is
\begin{equation}
\label{eq:mL}
m(L)=\begin{cases} L, & L\notin\big(t_j(e)-\Delta,\ t_j(e)+\Delta\big),\\ t_j(e)+\Delta, & \text{otherwise},\end{cases}
\end{equation}
a nondecreasing function of $L$. The sweep that takes the least element at every point in the order $\prec_i$ is therefore admissible, and by induction along $\prec_i$ every admissible plan is no earlier at any point.

\emph{(b)} If no frozen neighbor lies on the remaining path of $i$, the level-0 problem has no clearance constraint, and its least plan is $\delta_i=0$, i.e., $t^{(0)}=\tau$. By \eqref{eq:F}, the precedence predicted by $\tau$ is $F$.

\emph{(c)} Let $L_v=\tau_v(e)+\bar\delta_v$ and $t_v=t^{(1)}_v(e)$ for $v\in\{i,j\}$; by (a), $t_v$ is given by \eqref{eq:mL} with respect to the level-0 passage $\tau(e)$ of the other agent. Since $L_j\geq\tau_j(e)>\tau_i(e)-\Delta$, agent $j$ cannot pass before the reference of $i$, and
\begin{equation}
t_j=\max\{L_j,\ \tau_i(e)+\Delta\}.
\end{equation}
If $e$ is separable and $\bar\delta_i\leq w_e-\Delta$, then $L_i\leq\tau_j(e)-\Delta$, and $t_i=L_i<\tau_j(e)\leq t_j$. If $e$ is tight, then $L_i\geq\tau_i(e)>\tau_j(e)-\Delta$, and
\begin{equation}
t_i=\max\{L_i,\ \tau_j(e)+\Delta\}>\tau_i(e)+\Delta.
\end{equation}
Hence $t_j>t_i$ if and only if $L_j>t_i$, that is,
\begin{equation}
\bar\delta_j>\Delta\quad\text{and}\quad\bar\delta_j>\bar\delta_i-w_e.
\end{equation}
\end{IEEEproof}

\subsection{Least Delays as Longest Paths}
\label{app:paths}
We expand the feasibility criterion of Section~\ref{subsec:precedence} and the least delay vector. Fix a precedence $O$. Take the passages $(i,e)$, $e\in E_i$, as nodes, and add two kinds of arcs:
\begin{align}
(i,e^-)&\to(i,e), & \beta&=0, \label{eq:arcpath}\\
(f,e)&\to(h,e), & \beta&=\tau_f(e)+\Delta-\tau_h(e), \label{eq:arccross}
\end{align}
where $e=\{f,h\}$ and $O(e)=f$. Substituting $t=\tau+\delta$ in \eqref{eq:clear} gives $\delta_h(e)\geq\delta_f(e)+\tau_f(e)+\Delta-\tau_h(e)$, so \eqref{eq:delay}--\eqref{eq:clear} read
\begin{equation}
\label{eq:bellman}
\delta(x)\geq0,\; \delta(x)\geq\delta(y)+\beta(y,x)\;\text{for every arc } y\to x .
\end{equation}
These are difference constraints, read as arcs of a graph. They have a solution iff no directed cycle has positive weight. Consider a cycle with $q\geq1$ arcs \eqref{eq:arccross}, at $e_1,\dots,e_q$, with first agents $f_1,\dots,f_q$, where the second agent at $e_m$ is $f_{m+1}$ (indices mod $q$) and it runs along its path from $e_m$ to $e_{m+1}$. By \eqref{eq:arcpath}--\eqref{eq:arccross} the weight of the cycle is
\begin{align}
&\sum_{m=1}^{q}\big(\tau_{f_m}(e_m)+\Delta-\tau_{f_{m+1}}(e_m)\big) \nonumber\\
&\qquad=q\Delta+\sum_{m=1}^{q}\big(\tau_{f_{m+1}}(e_{m+1})-\tau_{f_{m+1}}(e_m)\big), \label{eq:cycleweight}
\end{align}
after shifting the index of the first sum. Each term of the last sum is positive, because $e_m\prec_{f_{m+1}}e_{m+1}$ and $\tau$ increases along a path. So every such cycle has positive weight for every $\Delta>0$ and every $\tau$, and the existence of a cycle depends on $O$ and the orders $\prec_i$ only. This is the feasibility criterion, and these cycles are the coherent cycles of Section~\ref{subsec:precedence}. In words, a coherent cycle asks each of its passages to come a positive time after itself, which no delays can achieve, whatever the clearance.

If $O$ is feasible, the graph has no cycle with an arc \eqref{eq:arccross}, and the least solution of \eqref{eq:bellman} is
\begin{equation}
\label{eq:longest}
\delta^O(x)=\max\Big\{0,\ \max_{P\to x}\sum_{(y,z)\in P}\beta(y,z)\Big\},
\end{equation}
the maximum over paths $P$ ending at $x$. Every path sum in \eqref{eq:longest} is a multiple of $\Delta$ plus a signed sum of entries of $\tau$, so $\delta^O$ is continuous and piecewise linear in $\tau$.

\subsection{Invariance of the Cost, Term by Term}
\label{app:terms}
Let $g$ be a rigid motion with rotation $R$ of angle $\vartheta$, let primes denote transported quantities, $p'=g(p)$, $\theta'=\theta+\vartheta$, $v'=v$, $a'=a$, $\omega'=\omega$, and let $\Gamma$ transport the path $r'=g(r)$, the exit point and the neighbors. We check \eqref{eq:ocp}.

\emph{Dynamics.} By \eqref{eq:kin}, $\dot p'=R\dot p=v'[\cos\theta',\sin\theta']^\top$, $\dot v'=a'$ and $\dot\theta'=\omega'$, so feasible trajectories map onto feasible trajectories.

\emph{Distances, angles and inputs.} Rigid motions preserve distances, so $D_{ij}$, the distance $d(p_i,r_i)$ to the path and the distance to the exit point are unchanged; $c^{\mathrm{veh}}$ is a sum over neighbors and does not depend on their labels, and $c^{\mathrm{road}}$ and the corridor constraint are unchanged because the road is invariant (Definition~\ref{def:sym}(a)). Heading differences $\theta_i-\theta^r_i$ are unchanged, and the speed and input terms contain no position. Hence $\xi\mapsto g\cdot\xi$ is a bijection between the feasible sets with $J(g\cdot\xi\,|\,g\cdot\Xi_{-i};\,g\,r_i)=J(\xi\,|\,\Xi_{-i};\,r_i)$, which is \eqref{eq:inv-cost}.

\bibliographystyle{IEEEtran_doi}
\bibliography{refs}

\ifblind\else
\vspace{-8mm}
\begin{IEEEbiography}[{\includegraphics[width=1in,height=1.25in,clip,keepaspectratio]{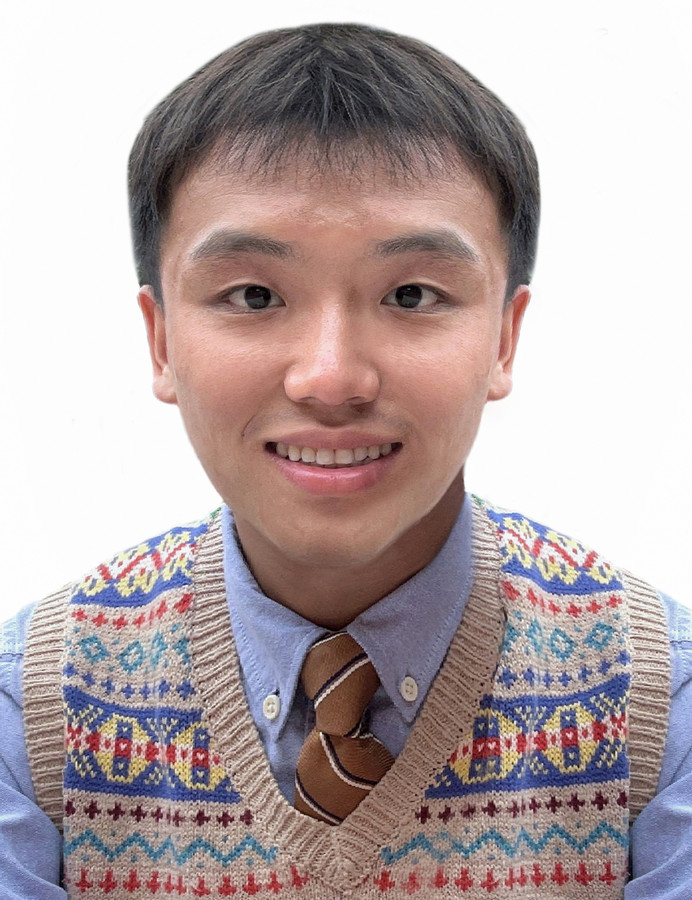}}]{Zhihao Lin}
received the Ph.D. degree in autonomous systems and connectivity from the University of Glasgow, Glasgow, U.K., in
2026. He is currently a JSPS Postdoctoral Fellow at the Graduate School of Information Science and Technology, The
University of Osaka, Japan. His research interests include multi-agent coordination, game theory, and safe autonomous driving.
\end{IEEEbiography}

\vspace{-8mm}
\begin{IEEEbiography}[{\includegraphics[width=1in,height=1.25in,clip,keepaspectratio]{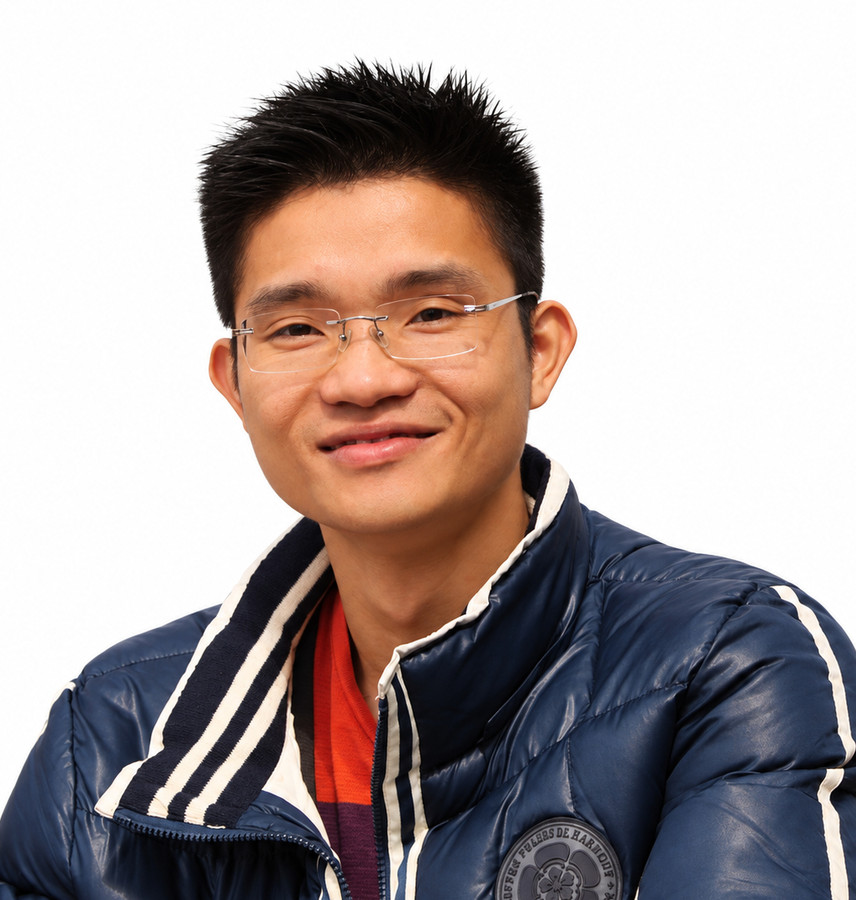}}]{Anh-Tu Nguyen}
(Senior Member, IEEE) received the Ph.D. degree in automatic control from the Universit\'e Polytechnique
Hauts-de-France, Valenciennes, France, in 2013. He is currently an Associate Professor with INSA Hauts-de-France,
Universit\'e Polytechnique Hauts-de-France. His research interests include robust control and estimation, cybernetic
control systems, and mechatronic applications. He serves as an Associate Editor for the \textsc{IEEE/ASME
Transactions on Mechatronics}, the \textsc{IEEE Transactions on Automation Science and Engineering}, the
\textsc{IEEE Transactions on Intelligent Transportation Systems}, \emph{Control Engineering Practice},
\emph{Engineering Applications of Artificial Intelligence}, and \emph{ISA Transactions}.
\end{IEEEbiography}

\vspace{-8mm}
\begin{IEEEbiography}[{\includegraphics[width=1in,height=1.25in,clip,keepaspectratio]{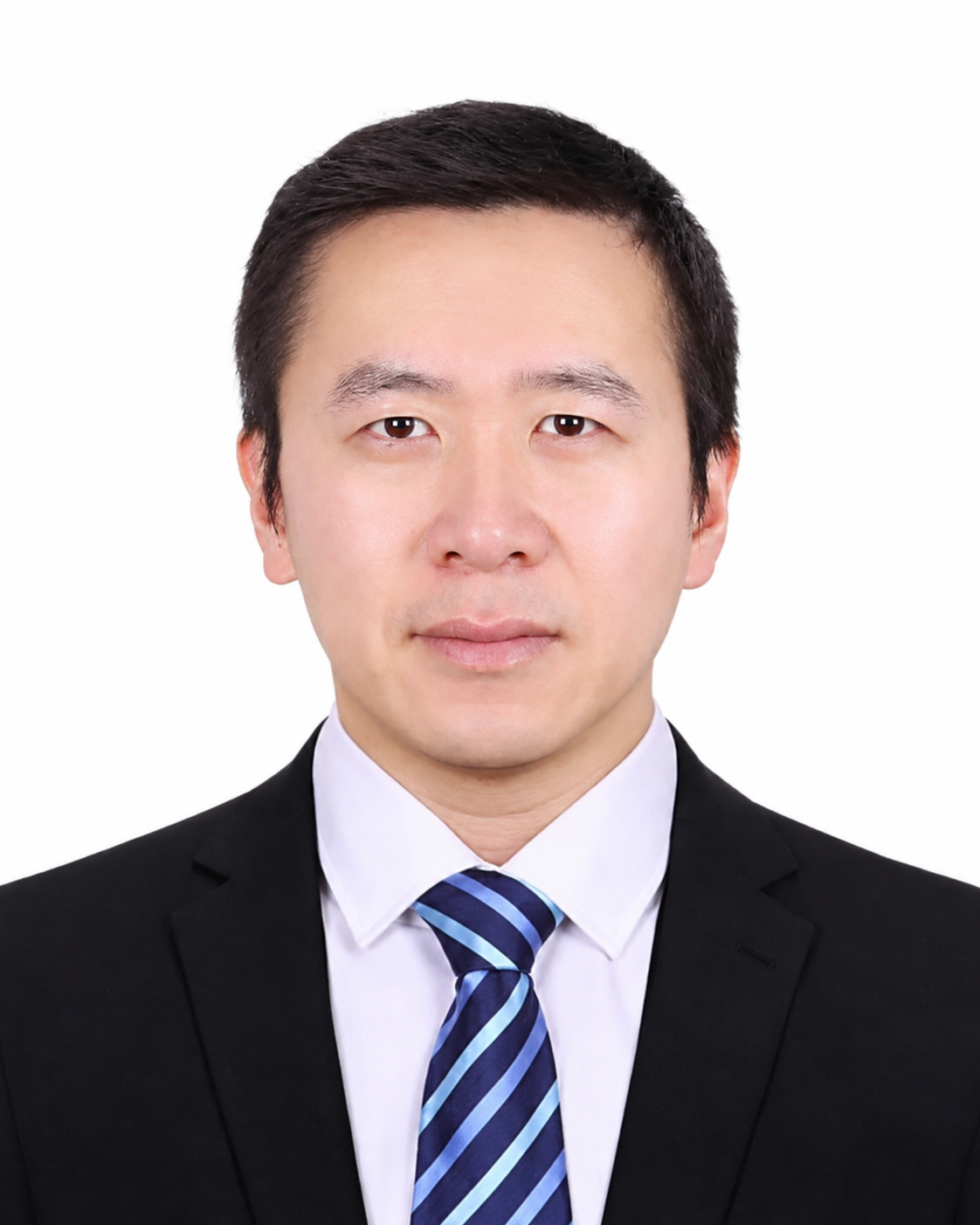}}]{Hui Zhang}
(Fellow, IEEE) received the B.Sc. degree in mechanical design manufacturing and automation from the Harbin Institute of Technology, Weihai, China, in 2006, the M.Sc. degree in automotive engineering from Jilin University, Changchun, China, in 2008, and the Ph.D. degree in mechanical engineering from the University of Victoria, Victoria, BC, Canada, in 2012. He has been a Professor with the School of Transportation Science and Technology, Beihang University, Beijing, China, since 2016. His research interests include special vehicle design, vehicle dynamics control, and intelligent driving.

Dr. Zhang is a member of SAE International and ASME. He received the 2017 \textsc{IEEE Transactions on Fuzzy Systems} Outstanding Paper Award, the 2018 SAE Ralph R. Teetor Educational Award, the IEEE Vehicular Technology Society 2019 Best Vehicular Electronics Paper Award, the 2022 IEEE IES Early Career Award, and the 2025 SAE Forest R. McFarland Award.
\end{IEEEbiography}

\vspace{-8mm}
\begin{IEEEbiography}[{\includegraphics[width=1in,height=1.25in,clip,keepaspectratio]{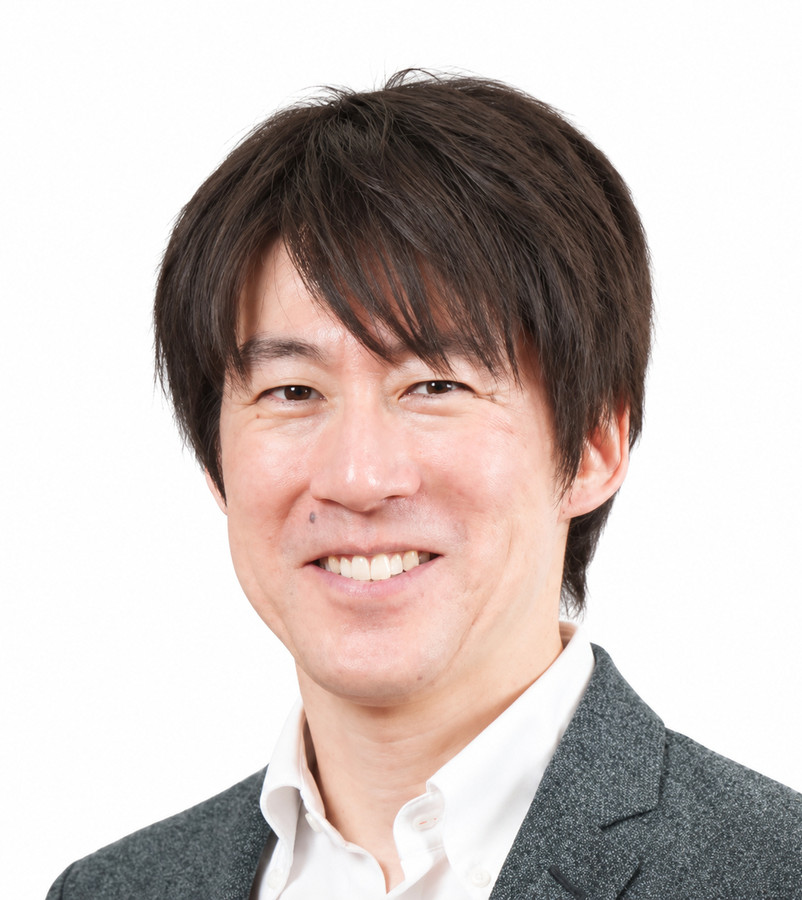}}]{Yoshinobu Kawahara}
received the B.S., M.S., and Ph.D. degrees in engineering from the University of Tokyo, Japan, in 2003, 2005, and
2008. He is a Professor with the Graduate School of Information Science and Technology, The University of Osaka,
Japan, Team Director of the Dynamical Systems Learning Team at the RIKEN Center for Advanced Intelligence Project,
and a Project Manager of the JST Moonshot R\&D Program (Goal 3). He was previously a Professor with the Institute of
Mathematics for Industry, Kyushu University. He received the Young Scientists' Prize of the MEXT Commendation for
Science and Technology in 2020, and serves as an Action Editor for \emph{Transactions on Machine Learning Research}
and \emph{Neural Networks}. His research interests lie at the intersection of machine learning and dynamical
systems, including operator-theoretic methods and their applications.
\end{IEEEbiography}
\vfill
\fi

\end{document}